\documentclass[10pt,letterpaper,onecolumn]{article}
\usepackage[letterpaper,hmargin=2.5cm,top=2.55cm,bottom=2.5cm]{geometry}
\usepackage[T1]{fontenc}
\usepackage{helvet}
\usepackage[dvipsnames]{xcolor}
\usepackage[numbers,sort]{natbib}
\usepackage[hyphens]{url}
\usepackage[font=small,labelfont={sf,bf},labelsep=period]{caption}
\usepackage{titlesec}
\ifdefined\pdfminorversion\pdfminorversion=7\fi
\usepackage{amsmath,amssymb,amsthm}
\usepackage{graphicx}
\usepackage{booktabs,array,tabularx}
\usepackage{multirow}
\usepackage{tikz}
\usepackage{colortbl}
\usepackage{microtype}
\usepackage{seqsplit}
\usepackage{needspace}
\definecolor{vdTableInk}{HTML}{263D54}
\definecolor{vdRule}{HTML}{708497}
\definecolor{vdBand}{HTML}{EAF1F7}
\newcommand{\vdTableHead}[1]{{\sffamily\bfseries\color{vdTableInk}#1}}
\newcommand{\vdTableGroup}[2]{%
  \rowcolor{vdBand}[0pt][0pt]%
  \multicolumn{#1}{@{}l@{}}{\hspace{3pt}\strut\vdTableHead{#2}}}
\AddToHook{env/table/begin}{\arrayrulecolor{vdRule}\hypersetup{allcolors=vdTableInk}}

\AtBeginDocument{\lefthyphenmin=2\righthyphenmin=3}
\setcitestyle{numbers,square,comma}
\makeatletter
\def\NAT@cmprs{\z@}
\makeatother

\definecolor{headingblue}{HTML}{2468A8}
\definecolor{subheadingblue}{HTML}{315876}
\definecolor{abstractblue}{HTML}{F3F8FF}
\definecolor{linkviolet}{HTML}{624986}
\usepackage[colorlinks,allcolors=linkviolet]{hyperref}
\usepackage[nameinlink,capitalize]{cleveref}
\newcommand{\VDAuthor}[2]{\mbox{#1\textsuperscript{#2}}}
\newcommand{\VDAuthorMark}[1]{\kern.1em\raisebox{1.5pt}{#1}}
\newcommand{\VDAuthors}{%
  \VDAuthor{Jingqi Tian}{1,6\VDAuthorMark{*}}, \VDAuthor{Zixiang Xu}{2,6\VDAuthorMark{*}}, \VDAuthor{Yiheng Du}{3,6\VDAuthorMark{*}}, \VDAuthor{Xu Jiang}{3,6}, \VDAuthor{Junyuan Xiao}{1},\\
  \VDAuthor{Xingming Shui}{1}, \VDAuthor{Qingqian Yang}{4}, \VDAuthor{Zhihuan Jiang}{5}, \VDAuthor{Deyi Zhu}{1},\\
  \VDAuthor{Wenhao Zhang}{3,6}, \VDAuthor{Jiayu Ding}{3,6}, \VDAuthor{Kuanwei Lin}{3,6}, \VDAuthor{Hongbo Jin}{3,6\VDAuthorMark{\textdagger}}}
\newcommand{\VDAffiliations}{%
  \textsuperscript{1}Tsinghua University\quad
  \textsuperscript{2}University of Southern California\quad
  \textsuperscript{3}Peking University\\
  \textsuperscript{4}Stevens Institute of Technology\quad
  \textsuperscript{5}University of Hong Kong\quad
  \textsuperscript{6}Inkmind.AI}

\newcommand{\VDPaperTitle}{VisualDecision: Stability of Visual Decision Models}
\hypersetup{pdftitle={\VDPaperTitle},
  pdfauthor={Jingqi Tian, Zixiang Xu, Yiheng Du, Xu Jiang, Junyuan Xiao, Xingming Shui, Qingqian Yang, Zhihuan Jiang, Deyi Zhu, Wenhao Zhang, Jiayu Ding, Kuanwei Lin, Hongbo Jin}}
\titleformat*{\section}{\large\sffamily\bfseries\color{headingblue}}
\titleformat*{\subsection}{\normalsize\sffamily\bfseries\color{subheadingblue}}
\titleformat*{\subsubsection}{\normalsize\sffamily\bfseries\color{subheadingblue}}
\titlespacing*{\section}{0pt}{14pt plus 3pt minus 2pt}{5pt}
\titlespacing*{\subsection}{0pt}{10pt plus 2pt minus 1pt}{3pt}
\makeatletter
\newcommand{\ps@vdtitle}{%
  \ps@plain
  \def\@oddfoot{%
    \rlap{\raisebox{11pt}[0pt][0pt]{\vbox{%
      \hrule width .4\textwidth height .4pt\vskip 3pt
      \hbox{\sffamily\small
        \textsuperscript{\ensuremath{\ast}}Equal contribution.\quad
        \textsuperscript{\ensuremath{\dagger}}Corresponding author.}}}}%
    \hfil\thepage\hfil}%
  \let\@evenfoot\@oddfoot}
\newcommand{\VDTitleBlock}[1]{%
  \thispagestyle{vdtitle}%
  \begingroup
  \setlength{\parskip}{0pt}
  \vspace*{-0.65cm}
  \noindent\includegraphics[height=.82cm]{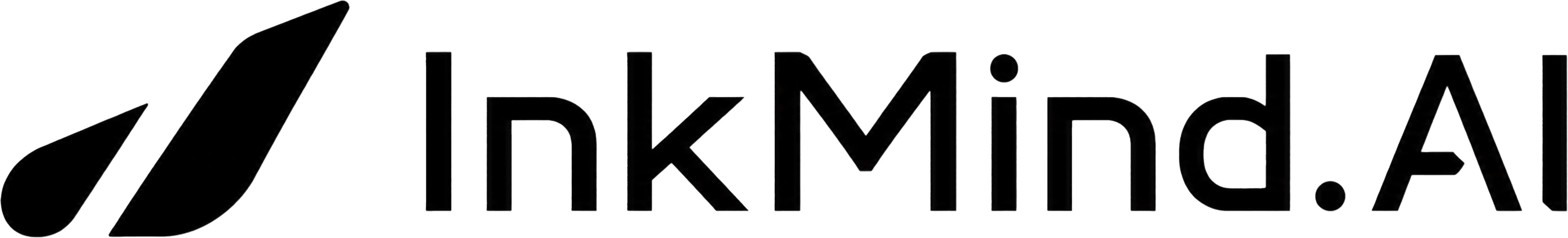}\par\vspace{5pt}
  {\color{headingblue}\hrule height .5pt}\vspace{11pt}
  {\centering\sffamily\bfseries\fontsize{17}{20}\selectfont #1\par}
  \vspace{11pt}{\color{headingblue}\hrule height .5pt}\vspace{12pt}
  {\centering\sffamily\bfseries\fontsize{11}{15}\selectfont\VDAuthors\par}
  \vspace{5pt}
  {\centering\sffamily\small\VDAffiliations\par}
  \endgroup\vspace{11pt}}
\makeatother

\newsavebox{\VDAbstractBox}
\renewenvironment{abstract}{%
  \begin{lrbox}{\VDAbstractBox}\begin{minipage}{\dimexpr\linewidth-28pt\relax}
  {\centering\sffamily\bfseries\large\color{headingblue}Abstract\par}
  \vspace{6pt}\noindent\ignorespaces
}{%
  \end{minipage}\end{lrbox}%
  \noindent\tikz\node[rounded corners=4pt,fill=abstractblue,inner xsep=14pt,inner ysep=13pt,outer sep=0pt]{\usebox{\VDAbstractBox}};\par}

\begin{document}
\VDTitleBlock{\VDPaperTitle}
\begin{abstract}
Visual decision models are increasingly deployed to make discrete, image-grounded choices across interactive and analytical workflows, where predictions should remain consistent when visual presentation changes without altering underlying evidence. However, aggregate accuracy masks opposing correctness changes, while same-image repetition fails to capture sensitivity across visual variants. To bridge this gap, we introduce VisualDecision, a controlled stability benchmark comprising 386 finite-choice questions spanning six visual domains from seven datasets. Using 17 operations across four transformation families, we construct 5561 visual variants of 382 questions under question-specific evidence constraints, each verified for evidence preservation and answer validity by three independent, model-blind annotators. We evaluate 13 native decision and greedy generative deployments with three repeated calls per baseline and variant. We decompose cross-image disagreement into repeat variability and visual shift, estimating the latter without finite-repeat bias under independent sampling from fixed answer distributions. Our evaluation exposes substantial correctness turnover hidden by aggregate accuracy: for GPT-6 Luna (Decisions), 5.32\% of valid pairs differ in correctness despite a net accuracy drop of only 0.40 percentage points. Furthermore, seven deployments with unanimous observed valid repeats still change answers under evidence-preserving edits, with six showing their largest source-level shift on Geometry3K. Accounting for repeat variability changes point-estimate orderings among deployments. At equal call budgets, visual probes improve selected repeat-based error rankings, but do not consistently improve voting or outperform native confidence. These results support paired, repeat-aware comparisons alongside aggregate accuracy for evaluating visual decision models.
\par\smallskip
{\small\sffamily\raggedright\hypersetup{urlcolor=headingblue}%
  \textbf{Project Page:} \url{https://trilarflagz.github.io/VisualDecision/}\\
  \textbf{Code:} \url{https://github.com/Trilarflagz/VisualDecision}\par}
\end{abstract}

\vspace{-6pt}
\begin{figure}[tbp]
  \centering
  \includegraphics[width=\linewidth]{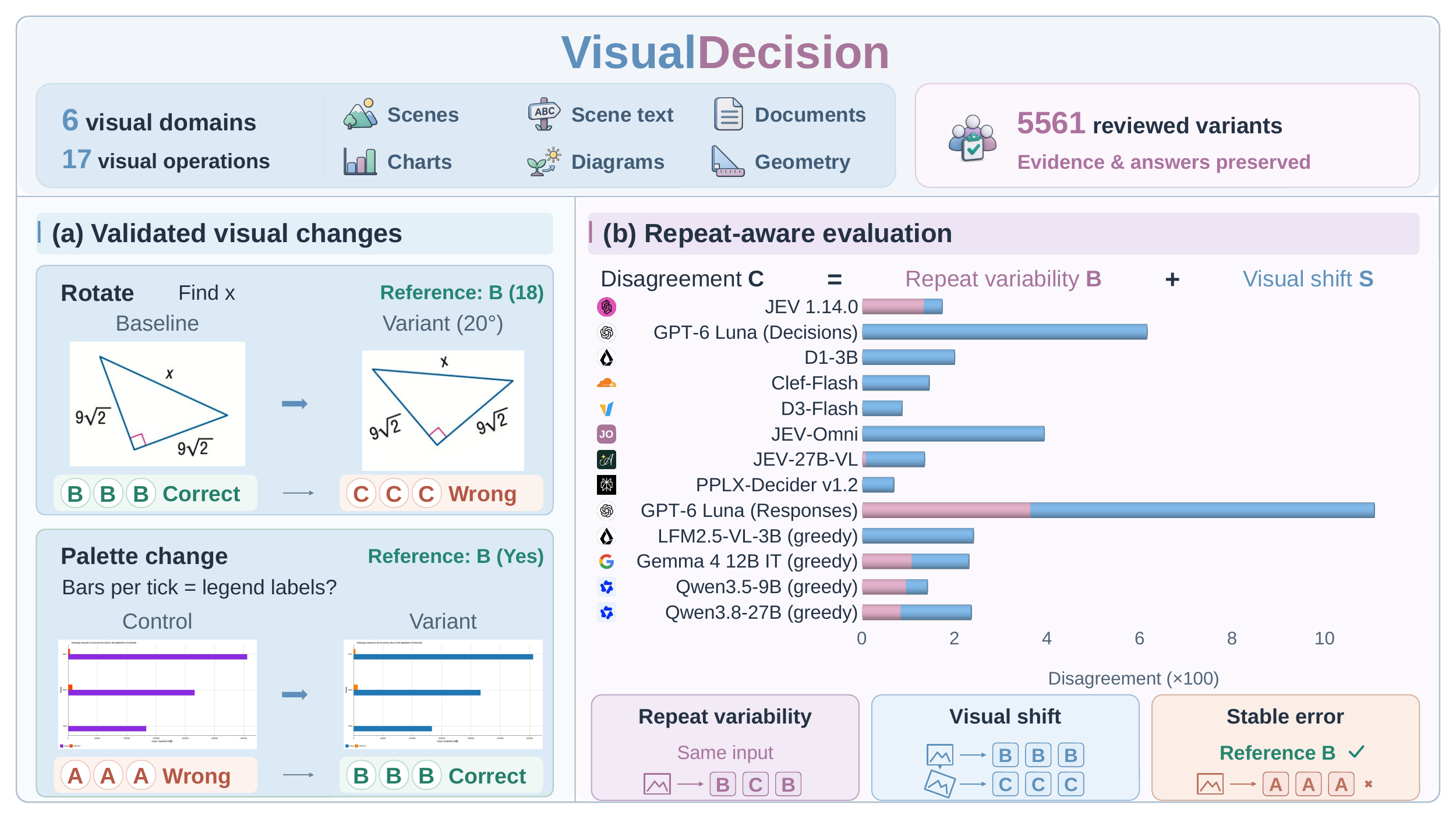}
  \caption{\textbf{VisualDecision overview.} \textbf{(a)} Three calls agree per image but change after evidence-preserving edits. \textbf{(b)} Disagreement combines repeat variability and visual shift, $\widehat C=\widehat B+\widehat S$. Letters denote responses.}
  \label{fig:protocol}
\end{figure}

\section{Introduction}
\label{sec:introduction}

We study \emph{visual decision models}: systems that map an image, a question, and a finite option set to a discrete choice. Native decision interfaces return a choice and its option probabilities directly; greedy generative interfaces produce text without sampling, which we map to a choice. A \emph{deployment} fixes the model, interface, preprocessing, and decoding. Its choices should remain stable under visual changes that preserve the decisive evidence. Yet aggregate accuracy can conceal opposing correctness changes, and same-image repetition does not test stability across presentations. \Cref{fig:protocol} illustrates this gap: answers agree on each image but change after evidence-preserving rotation or palette edits.

Existing benchmarks examine common corruptions, perception consistency, image restyling, and mathematical variants~\cite{hendrycks2019benchmarking,yuan2021perception,chou2025mmr3,zou2025dynamath}, with recent studies also evaluating repeated identical inputs. However, these evaluations do not isolate presentation-induced changes in finite-choice answer distributions under independently verified, question-specific evidence preservation. This requires checking that each edit preserves the evidence needed for its question---a crop may preserve text but remove a counted object---and subtracting repeat variability measured on both presentations.

We introduce \textbf{VisualDecision}, a controlled stability benchmark. It comprises 386 finite-choice questions from seven datasets across six domains (\cref{tab:benchmark-overview}). Seventeen operations across four transformation families yield 5561 visual variants of 382 questions. Three independent annotators, blinded to outputs, review every variant for evidence preservation and answer validity. We evaluate 13 deployments with three separate calls per baseline and variant. The identity $C=B+S$ decomposes cross-image disagreement $C$ into mean repeat disagreement $B$ and visual shift $S$ between valid-answer distributions~\cite{gretton2012kernel,sejdinovic2013equivalence}. Under independent sampling from fixed answer distributions, finite-repeat correction yields an unbiased estimator of $S$. Paired correctness analysis measures changes hidden by aggregate accuracy.

Three findings follow. First, accuracy hides correctness turnover: for GPT-6 Luna (Decisions), 5.32\% of valid pairs differ in correctness while accuracy decreases by only 0.40 percentage points (\cref{fig:reliability-outcomes}). Second, seven of the 13 deployments have unanimous observed valid repeats, yet all seven change answers across presentations; six show their largest source-level visual shift on Geometry3K. Third, repeat variability accounts for much of the raw disagreement where repeats vary: 77.1\% for JEV 1.14.0 and 67.6\% for Qwen3.5-9B. We also test whether visual sensitivity supplies useful error signals. At equal call budgets, visual probes improve selected repeat-based rankings, but native confidence remains a strong baseline and only one voting interval favors variants.

Our contributions are threefold:
\begin{itemize}
    \item \textbf{An evidence-preserving visual stability benchmark.} Question-specific edits, matched rendering controls, and independent human review support controlled comparisons across six domains.

    \item \textbf{Repeat-aware measurement of visual decisions.} We combine repeated evaluation of both presentations, finite-repeat correction, and paired correctness analysis.

    \item \textbf{Evidence on stability and utility.} We expose correctness turnover, visual shift under unanimous observed repeats, and the contribution of repeat variability, then test when visual probes help error ranking and voting.
\end{itemize}

\section{Related Work}
\label{sec:related}

\noindent\textbf{Visual decisions and robustness.}
Visual decisions arise as direct finite-choice outputs or as generated text~\cite{tommasino2026pathjev,xu2026jevout}. Robustness benchmarks apply common image corruptions~\cite{hendrycks2019benchmarking}, small translations and rescalings can change CNN predictions~\cite{azulay2019why}, and invariant and covariant edits test VQA consistency~\cite{agarwal2020causal}. Recent studies examine adversarial inputs, correctness outcomes, and representations~\cite{lan2026decisionrobust,wani2026sameanswer}. In audio-visual segmentation and reasoning, competing sounds can obscure which visual evidence is relevant~\cite{tian2026delayed,shui2026op}. VisualDecision combines question-specific evidence rules with independent review of every visual variant.

\noindent\textbf{Consistency and repeated evaluation.}
Consistency studies examine rephrasings and image--question relations~\cite{shah2019cycle,yuan2021perception,jimenez2022carets}. MM-R$^3$ compares identical-input sampling with semantic variations, while DynaMath measures repetition consistency alongside mathematical variants~\cite{chou2025mmr3,zou2025dynamath}. CALM also tests unchanged queries and modified contexts~\cite{ye2024calm}. In world models, consistency concerns scene structure across viewpoints and alignment across generated modalities~\cite{xiao2026cohereworldreinforcingspatiallonghorizon,xiao2026divide}. Across longer sequences, tracking visual evidence also supports counting repeated actions and recalling earlier observations for a later answer or action~\cite{xiao2026diffracrepetitiveactioncounting,jin2026videomem,du2026rmr}. VisualDecision repeats both sides of each verified baseline--variant pair and removes their repeat variability, identifying visual shift as half the squared distance between valid-answer distributions~\cite{gretton2012kernel,sejdinovic2013equivalence}.

\noindent\textbf{Confidence, probing, and selective answering.}
Confidence and output consistency support error detection and selective prediction in visual question answering~\cite{whitehead2022reliable,eisenschlos2024selective,khan2024consistency}. Test-time augmentation aggregates views for uncertainty estimation~\cite{ayhan2018tta} or accuracy, and can turn correct predictions incorrect as net accuracy rises~\cite{shanmugam2021better}. Video reasoning methods also examine how to supervise intermediate reasoning steps and when additional reasoning tokens are warranted~\cite{lin2026visd,tian2026adathinkv}. We use evidence-preserving variants as probes and compare them with same-image repeats at equal call budgets, for error prediction on an independent held-out call and for voting.

\section{VisualDecision Benchmark}
\label{sec:data}

\begin{figure}[tbp]
\centering
\includegraphics[width=\linewidth]{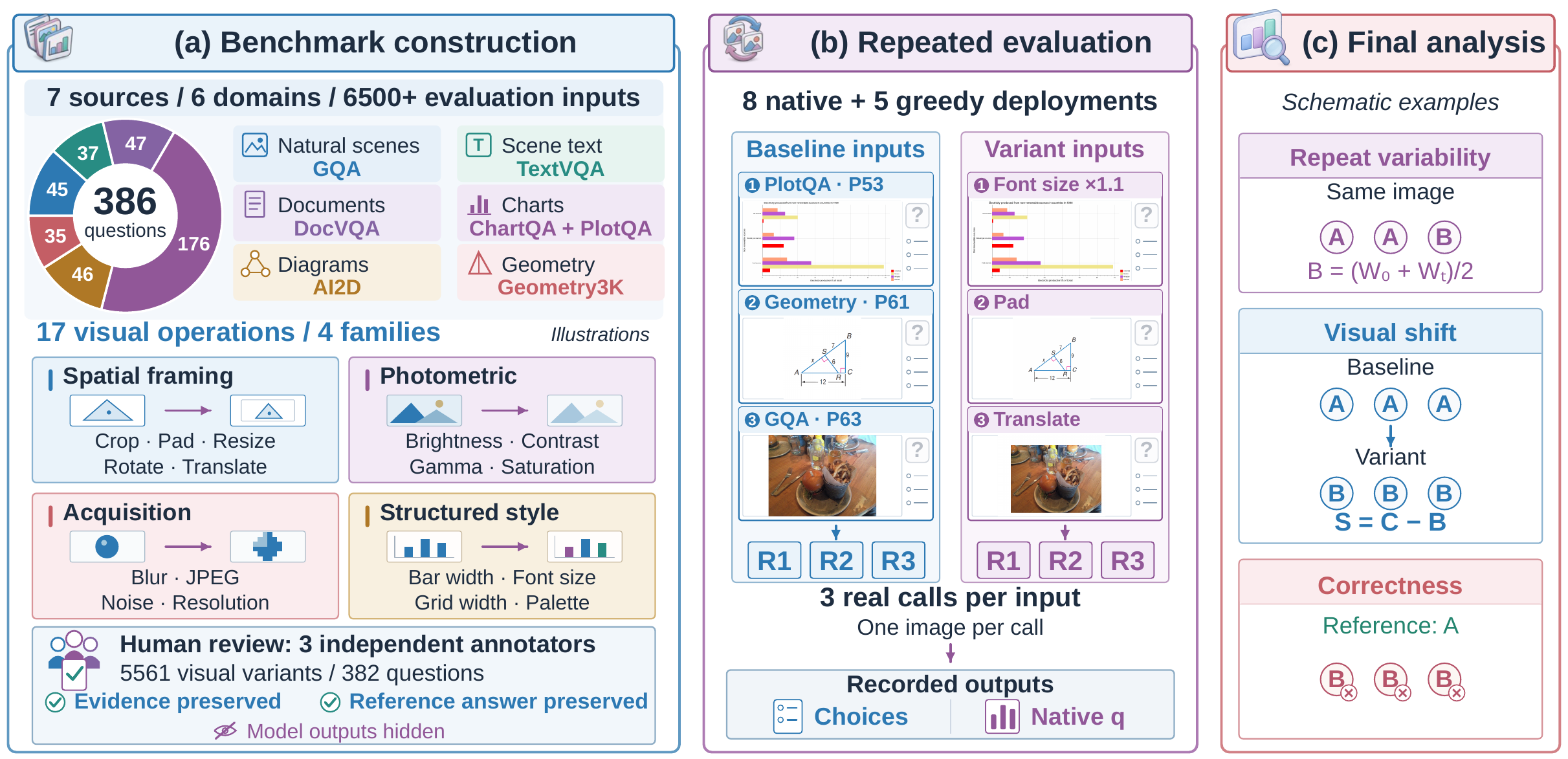}
\caption{\textbf{VisualDecision pipeline.} \textbf{(a)} Evidence-constrained edits and independent, model-blind review. \textbf{(b)} Three calls per baseline and variant. \textbf{(c)} Separate analysis of repeat variability, visual shift, and correctness.}
\label{fig:evaluation-framework}
\end{figure}

VisualDecision changes image presentation while holding questions, answer identities, and decisive evidence fixed (\cref{fig:evaluation-framework}).

\subsection{Task coverage}
\label{sec:data-sources}

The benchmark spans six domains drawn from seven sources: GQA~\cite{hudson2019gqa} for scenes, TextVQA~\cite{singh2019textvqa} for scene text, DocVQA~\cite{mathew2021docvqa} for documents, ChartQA and PlotQA~\cite{masry2022chartqa,methani2020plotqa} for charts, AI2D~\cite{kembhavi2016ai2d} for scientific diagrams, and Geometry3K~\cite{lu2021intergps} for geometry. \Cref{tab:benchmark-overview} summarizes coverage.

\begin{table}[tbp]
\centering
\caption{\textbf{Benchmark coverage and preserved evidence.} Visual analyses use questions with reviewed variants. The full inventory includes baselines, visual variants, matched controls, and separate language and choice-order variants.}
\label{tab:benchmark-overview}
\label{tab:inventory}
\begingroup
\small
\setlength{\tabcolsep}{3.5pt}
\renewcommand{\arraystretch}{1.15}
\begin{tabularx}{\linewidth}{@{}ll r r r r >{\raggedright\arraybackslash}X@{}}
\toprule
\multirow{2}{*}{\vdTableHead{Domain}}
& \multirow{2}{*}{\vdTableHead{Source}}
& \multicolumn{2}{c}{\vdTableHead{Questions}}
& \multicolumn{2}{c}{\vdTableHead{Evaluation inputs}}
& \multirow{2}{*}{\vdTableHead{Preserved evidence}} \\
\cmidrule(lr){3-4}\cmidrule(lr){5-6}
& & All & \shortstack[r]{With\\variants}
& \shortstack[r]{Visual\\variants} & \shortstack[r]{All\\versions} & \\
\midrule
Scenes & GQA & 45 & 45 & 751 & 837
& Objects, attributes, and spatial relations. \\
\addlinespace[2pt]
Scene text & TextVQA & 37 & 37 & 696 & 802
& Answer-bearing text and visual context. \\
\addlinespace[2pt]
Documents & DocVQA & 47 & 47 & 811 & 941
& Required fields, values, and associations. \\
\addlinespace[2pt]
Charts & ChartQA & 50 & 50 & 741 & 818
& Values, units, labels, and legend mapping. \\
& PlotQA & 126 & 122 & 1244 & 1501
& Data and series identities; matched renderer. \\
\addlinespace[2pt]
Diagrams & AI2D & 46 & 46 & 833 & 1027
& Labeled components, relations, and arrows. \\
\addlinespace[2pt]
Geometry & Geometry3K & 35 & 35 & 485 & 578
& Lengths, angles, and labeled relations. \\
\midrule
\multicolumn{2}{@{}l}{\textbf{Total}\enspace{\footnotesize 6 domains / 7 sources}}
& \textbf{386} & \textbf{382}
& \textbf{5561} & \textbf{6504}
& \textbf{Evidence and answers retained.} \\
\bottomrule
\end{tabularx}
\par\smallskip
{\footnotesize\raggedright \textbf{Independent human review.} Every visual variant was checked by three annotators for naturalness, answer validity, and task evidence.\par}
\endgroup
\end{table}

Each instance pairs an image, a question, a finite option set $\mathcal A_i$, a reference $g_i$, and supporting evidence. Native multiple-choice items retain their options. For open-ended items, GPT-6 Luna~\cite{openai2026decisions} proposes distractors, and manual review verifies the reference and distractors before evaluation. All deployments receive the same fixed options and choice identities for direct answer comparison across presentations.

\subsection{Controlled edits}
\label{sec:data-operations}

\begin{figure}[tbp]
\centering
\includegraphics[width=\linewidth]{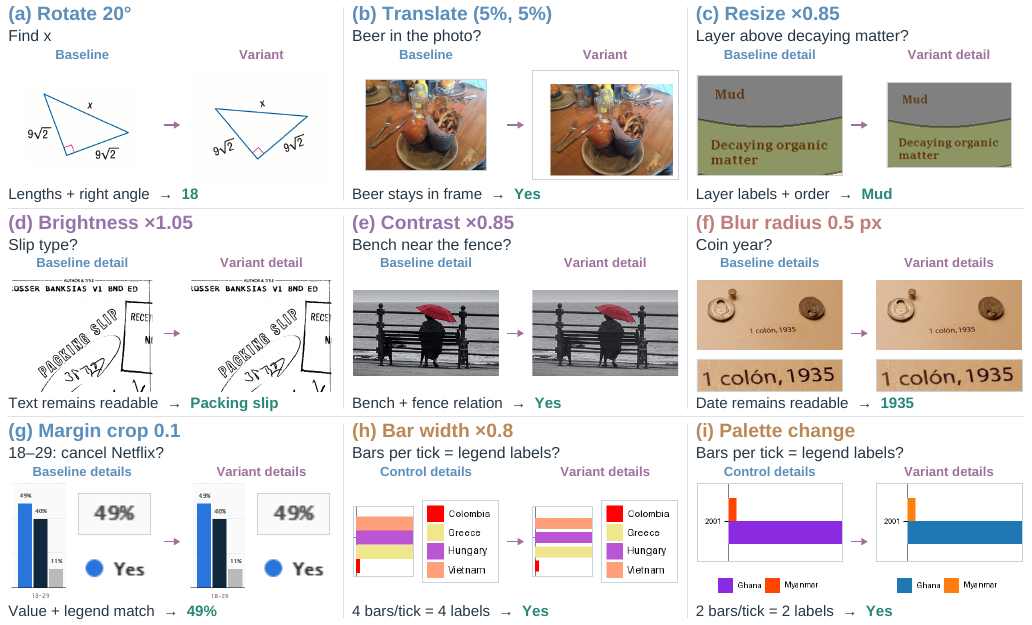}
\caption{\textbf{Evidence preserved under nine visual edits.} Each panel names the preserved evidence, followed by the reference answer in green. Panels (a,b) show full images; (c--i) show matched-scale details. Panels (h,i) use matched renderer controls.}
\label{fig:operation-evidence}
\end{figure}

The 17 operations in \cref{tab:operation-taxonomy} cover spatial framing, photometric appearance, acquisition quality, and structured chart style. Question-specific rules pair each operation and strength with the evidence it preserves (\cref{fig:operation-evidence}): crops retain every counted object, rotations use questions with orientation-independent answers, and appearance or quality edits preserve required text, boundaries, and color relations. PlotQA style edits use an unmodified chart from the same renderer and recomputed references, separating the style change from rendering differences. Admissibility and edit strengths are fixed before observing outputs from the evaluated deployments.

\begin{table}[tbp]
\centering
\caption{\textbf{Visual operations and evidence constraints.} Seventeen operations span four transformation families, with settings chosen to preserve question-specific evidence. Letters identify examples in \cref{fig:operation-evidence}; chart-style edits use matched renderer controls.}
\label{tab:operation-taxonomy}
\begingroup
\small
\setlength{\tabcolsep}{4pt}
\renewcommand{\arraystretch}{1.10}
\newcommand{\oprule}{\addlinespace[1.5pt]}
\newcommand{\opcase}[1]{\,(#1)}
\newcommand{\opfamily}[2]{%
  \vdTableGroup{3}{#1\enspace\textnormal{(#2 variants)}}\\}
\begin{tabularx}{\textwidth}{@{}
  >{\raggedright\arraybackslash}p{56pt}
  >{\raggedright\arraybackslash}p{143pt}
  >{\raggedright\arraybackslash}X@{}}
\toprule
\vdTableHead{Operation} & \vdTableHead{Applied settings} & \vdTableHead{Evidence and control} \\
\midrule
\opfamily{Spatial framing}{1445}
Crop\opcase{g}
& Evidence box + white margin $0.20,\;0.10$
& Retain decisive objects, relations, and text; Geometry3K keeps full-image evidence. \\
\oprule
Pad
& Border fractions $0.05,\;0.10,\;0.20$
& Position-invariant questions; preserve the baseline image content. \\
\oprule
Resize\opcase{c}
& Factors $0.95,\;0.85,\;0.70$
& Uniform downscale; preserve required text height and decisive evidence. \\
\oprule
Rotate\opcase{a}
& $2^\circ,\;5^\circ,\;10^\circ,\;20^\circ$
& Orientation-invariant questions; expanded white canvas preserves the evidence. \\
\oprule
Translate\opcase{b}
& Offsets $(0.02,0.02),\;(0.05,0.05)$
& Position- and direction-invariant questions; white canvas fraction $0.10$. \\
\addlinespace[3pt]
\opfamily{Photometric}{1786}
Brightness\opcase{d}
& Factors $1.05,\;1.10,\;1.20$
& Keep required text legible and answer-defining color relations intact. \\
\oprule
Contrast\opcase{e}
& Factors $0.95,\;0.85,\;0.70$
& Keep required text legible and task-relevant boundaries distinguishable. \\
\oprule
Gamma
& LUT gamma $0.95,\;0.85,\;0.70$
& Preserve required text, color relations, and alpha. \\
\oprule
Saturation
& Factors $0.80,\;0.60$
& Questions with color-invariant answers; retain decisive objects, text, and relations. \\
\addlinespace[3pt]
\opfamily{Acquisition}{1759}
Blur\opcase{f}
& Radius $0.25,\;0.50,\;1.00$ px
& Keep required characters, boundaries, and symbols readable. \\
\oprule
JPEG
& Quality $95,\;85,\;70$; 4:4:4
& Non-opaque RGBA uses white compositing and a matched uncompressed control. \\
\oprule
Noise
& $\sigma=1,\;3,\;6$ (8-bit scale)
& Seeded Gaussian noise; retain decisive characters, boundaries, and symbols. \\
\oprule
Resolution
& Downsample $0.75,\;0.50$; restore size
& Keep required text height and decisive symbols after down/up-sampling. \\
\addlinespace[3pt]
\opfamily{Structured style}{571}
Bar width\opcase{h}
& Factors $0.80,\;0.60$
& Preserve values and series identities; keep positive gaps between bars. \\
\oprule
Font size
& Factors $1.10,\;1.20$
& Keep labels and units fully visible and separated. \\
\oprule
Grid width
& Stroke widths $2,\;3$
& Preserve values and legible labels while changing the grid strokes. \\
\oprule
Palette\opcase{i}
& Frozen palettes A, B
& Preserve series correspondence and queried colors; keep series distinguishable. \\
\bottomrule
\end{tabularx}
\endgroup

\end{table}

\subsection{Independent review}
\label{sec:data-validation}

Three annotators independently reviewed all 5561 visual variants against the corresponding baseline, question, options, and reference. Blinded to model outputs and answer changes, they assessed naturalness, unique correctness, and preservation of the evidence needed to answer the question. Majority review retained every variant. Each pair stays linked to its operation parameters and review judgments.

\section{Evaluation}
\label{sec:method}

\subsection{Repeated calls}
\label{sec:observations}

Native deployments return a choice and a probability vector $q$ over the option set $\mathcal A_i$. Greedy generative deployments use a shared zero-shot prompt with sampling and reasoning turned off.
A separate GPT-6 Luna~\cite{openai2026decisions} extractor receives the question, displayed options, complete final response, and finish reason, and maps an unambiguous chosen answer to a canonical identity.
The extractor is blind to the image, reference, source, transformation, and correctness. A text-only human review agreed with 189 of 191 checked judgments (supplementary material).
\emph{Planned accuracy} reports correct choices over all planned calls; \emph{valid-answer accuracy} uses valid choices as its denominator.

We issue $R=3$ separate calls to each baseline $t=0$ and each admissible variant $t$, holding deployment, preprocessing, prompt, and decoding fixed:
\begin{equation}
Y_{itr}\in\mathcal A_i\cup\{\bot\},\qquad
p_{it}(a)=P(Y_{itr}=a\mid Y_{itr}\ne\bot),
\label{eq:observation}
\end{equation}
where $r\in\{1,2,3\}$ indexes calls and $\bot$ records missing responses or non-choice answers. A \emph{valid pair} has at least one valid call on both the baseline and variant; stability estimation requires at least two per image.

\subsection{Stability decomposition}
\label{sec:stability-measures}

For valid-answer distributions $p_0,p_t$, independent valid calls yield within- and cross-image disagreement
\begin{equation}
W_t = 1-\sum_a p_t(a)^2,\qquad
C_{0t} = 1-\sum_a p_0(a)p_t(a).
\label{eq:within}
\end{equation}
The mean repeat disagreement $B_{0t}=\tfrac12(W_0+W_t)$ accounts for repeat variability on both presentations; subtracting it from $C_{0t}$ yields
\begin{equation}
S_{0t} = C_{0t}-B_{0t} = \tfrac12\sum_a\bigl(p_0(a)-p_t(a)\bigr)^2.
\label{eq:shift}
\end{equation}
Thus $C=B+S$ separates repeat variability from visual shift. Moreover, $S=0$ if and only if $p_0=p_t$, and under the equality kernel $k(a,b)=\mathbf 1[a=b]$, $2S$ equals the squared maximum mean discrepancy~\cite{gretton2012kernel,sejdinovic2013equivalence}.

\noindent\textbf{Unbiased estimation.}
Conditional on $n_0,n_t\ge2$ valid calls, our sampling model treats valid answers as iid within each presentation and the two sets of calls as independent. The U-statistics $\widehat W_t=\frac{1}{n_t(n_t-1)}\sum_{r\ne s}\mathbf 1[Y_{tr}\ne Y_{ts}]$ and $\widehat C_{0t}=\frac{1}{n_0 n_t}\sum_{r,s}\mathbf 1[Y_{0r}\ne Y_{ts}]$ then yield the unbiased estimator $\widehat S_{0t}=\widehat C_{0t}-\tfrac12(\widehat W_0+\widehat W_t)$.

\noindent\textbf{Finite-repeat correction.}
Let $\widetilde S_{0t}=\tfrac12\|\widehat p_0-\widehat p_t\|_2^2$ denote the plug-in estimate from empirical answer frequencies. Under the sampling model above,
\begin{equation}
E[\widetilde S_{0t}\mid n_0,n_t]
=S_{0t}+\frac{W_0}{2n_0}+\frac{W_t}{2n_t}.
\label{eq:finite-repeat-bias}
\end{equation}
For complete three-call groups, $E[\widetilde S_{0t}]=S_{0t}+B_{0t}/3$, so correction removes the finite-repeat contribution in expectation. For $p_0=p_t=(1/2,1/2)$, three calls per image give expected plug-in and corrected estimates of $1/6$ and zero, respectively. We retain signed $\widehat S_{0t}$ estimates to preserve unbiasedness, aggregating $C$, $B$, and $S$ over the same eligible pairs and weights.

\subsection{Correctness}
\label{sec:correctness}

For independent valid calls to a baseline and variant pair with valid-answer accuracies $a_0$ and $a_t$, the joint correct-to-error (CE) and error-to-correct (EC) rates are
\begin{equation}
\mathrm{CE}=a_0(1-a_t),\qquad
\mathrm{EC}=(1-a_0)a_t.
\label{eq:transitions}
\end{equation}
On valid pairs with common weights, $\mathrm{EC}-\mathrm{CE}=a_t-a_0$ gives the net accuracy change, while $\mathrm{CE}+\mathrm{EC}$ measures correctness turnover. Turnover can occur even when $S=0$, so it must be interpreted alongside visual shift. These joint rates compare independent calls, not a transition within one response. A \emph{stable error} is a complete three-call group in which every call returns the same wrong choice.

\subsection{Controlled visual probes}
\label{sec:utility-design}

We test whether visual sensitivity can supply useful error signals or improve answer selection, including when same-image answers agree. We preselect two admissible variants per eligible question, preferring distinct families, then distinct operations or strengths.

\noindent\textbf{Error ranking.}
Two probe calls predict errors on the held-out third baseline call: baseline calls 1 and 2 for the same-image strategy, or call 1 on each selected variant for the multi-image strategy. We compare area under the risk--coverage curve (AURC) on common valid questions, where lower is better. Answer disagreement provides a shared score across all deployments. Valid native $q$ vectors provide total variation ($q$-TV) and confidence $1-\max(\operatorname{mean}q_{\mathrm{probe}})$.

\noindent\textbf{Answer selection.}
Equal-budget three-call voting compares the three baseline calls with baseline call 1 plus one call on each selected variant. Plurality voting uses a fixed reference-independent tie rule and is scored by planned accuracy on all eligible questions.

\subsection{Aggregation}
\label{sec:inference}

Visual results include all 17 operations and average hierarchically across strengths, operations, transformation families, questions, and shared-source question groups, with equal weights at each level. The six domains receive equal final weight, and ChartQA and PlotQA share the chart-domain weight. Paired comparisons use the same eligible inputs and weights. Exploratory, unadjusted 95\% percentile intervals use 2000 source-stratified bootstrap resamples of shared-source question groups.

\section{Experiments}
\label{sec:experiments}

\subsection{Setup}
\label{sec:experimental-setup}

We evaluate eight native decision and five greedy generative deployments across local and hosted interfaces, with 19512 planned calls each. Every native call returns a valid choice and probability vector. \Cref{tab:native-results} reports planned accuracy and the disagreement decomposition.

\begin{table}[tbp]
\centering
\caption{\textbf{Accuracy and visual stability.} Six-domain averages. Planned accuracies use 386 baseline and 382 variant-eligible questions; their difference is not a paired change. Stability: at least two valid calls per image. Brackets: 95\% cluster-bootstrap CIs for visual shift $S$. $^{\dagger}$API route. $^{\ddagger}$Continuous batching.}
\label{tab:native-results}
\begingroup
\small
\setlength{\tabcolsep}{3pt}
\renewcommand{\arraystretch}{1.16}
\begin{tabular*}{\linewidth}{@{\extracolsep{\fill}}l r r r r r r l@{}}
\toprule
\multirow{2}{*}{\vdTableHead{Deployment}}
& \multicolumn{2}{c}{\vdTableHead{Accuracy} (\%)}
& \multirow{2}{*}{\vdTableHead{Pairs}}
& \multicolumn{4}{c@{}}{\vdTableHead{Stability} ($\times 100$ on valid pairs)} \\
\cmidrule(lr){2-3}\cmidrule(l){5-8}
& Baseline & Variant & & $\widehat C$ & $\widehat B$ & $\widehat S$ & 95\% CI for $S$ \\
\midrule
\vdTableGroup{8}{Native decision deployments} \\
\addlinespace[1pt]
JEV 1.14.0$^{\dagger}$~\cite{typesafe2026jev} & 95.83 & 95.52 & 5561 & 1.717 & 1.324 & 0.393 & [0.108, 0.798] \\
GPT-6 Luna (Decisions)$^{\dagger}$~\cite{openai2026decisions} & 87.16 & 86.75 & 5561 & 6.142 & 0.000 & 6.142 & [4.319, 8.041] \\
D1-3B~\cite{liquidai2026d1} & 89.80 & 89.13 & 5561 & 1.984 & 0.000 & 1.984 & [1.137, 3.065] \\
Clef-Flash~\cite{cloudflare2026clefflash} & 91.97 & 92.78 & 5561 & 1.435 & 0.000 & 1.435 & [0.589, 2.413] \\
D3-Flash~\cite{vllmsr2026d3flash} & 93.66 & 93.57 & 5561 & 0.851 & 0.000 & 0.851 & [0.391, 1.405] \\
JEV-Omni~\cite{akhilaaa32026jevomni} & 79.78 & 79.47 & 5561 & 3.919 & 0.000 & 3.919 & [2.651, 5.426] \\
JEV-27B-VL~\cite{autotrust2026jev27bvl} & 94.59 & 95.21 & 5561 & 1.334 & 0.073 & 1.261 & [0.653, 1.976] \\
PPLX-Decider v1.2~\cite{perplexity2026deciderv12} & 96.65 & 96.66 & 5561 & 0.672 & 0.000 & 0.672 & [0.178, 1.313] \\
\addlinespace[3pt]
\vdTableGroup{8}{Greedy generative deployments} \\
\addlinespace[1pt]
GPT-6 Luna (Responses)$^{\dagger}$~\cite{openai2026decisions} & 84.70 & 84.18 & 5458 & 11.047 & 3.630 & 7.417 & [5.541, 9.492] \\
LFM2.5-VL-3B~\cite{liquidai2026lfm25vl,amini2025lfm2} & 91.26 & 90.40 & 5489 & 2.390 & 0.000 & 2.390 & [1.467, 3.431] \\
Gemma 4 12B IT$^{\ddagger}$~\cite{google2026gemma4model,gemmateam2026gemma4} & 96.18 & 95.06 & 5530 & 2.294 & 1.063 & 1.231 & [0.594, 2.080] \\
Qwen3.5-9B$^{\ddagger}$~\cite{qwen2026qwen35} & 96.96 & 96.94 & 5559 & 1.397 & 0.944 & 0.453 & [0.032, 0.995] \\
Qwen3.8-27B$^{\ddagger}$~\cite{qwen2026qwen38} & 94.77 & 94.44 & 5552 & 2.344 & 0.825 & 1.520 & [0.830, 2.352] \\
\bottomrule
\end{tabular*}
\endgroup
\end{table}

\begin{figure}[tbp]
\centering
\includegraphics[width=\linewidth]{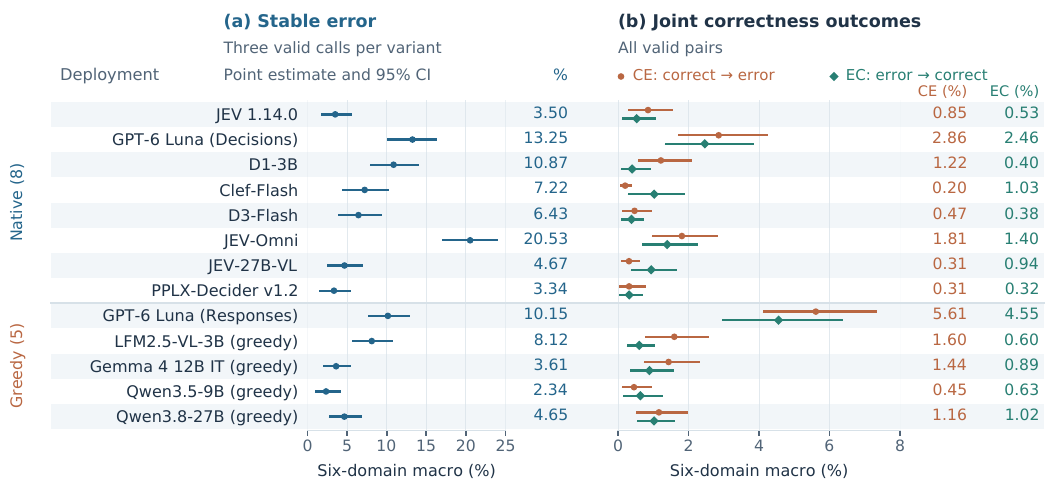}
\caption{\textbf{Repeated errors and correctness changes.} \textbf{(a)} Stable-error rate among complete variant groups (three valid calls). \textbf{(b)} Joint correct-to-error (CE) and error-to-correct (EC) rates on valid pairs. Bars: 95\% CIs.}
\label{fig:reliability-outcomes}
\end{figure}

\subsection{Correctness turnover behind stable accuracy}
\label{sec:rq3}

Paired correctness analysis reveals substantial turnover at nearly unchanged accuracy. For GPT-6 Luna (Decisions), CE and EC are 2.86\% and 2.46\% on valid pairs: 5.32\% differ in correctness while accuracy decreases by only 0.40 percentage points (\cref{fig:reliability-outcomes}), despite unanimous observed repeats on each image. Clef-Flash and JEV-27B-VL gain accuracy on net while turning correct baseline answers into errors.

Stable errors expose a different limitation of repetition. They occur in 2.34--20.53\% of complete variant groups across deployments (\cref{fig:reliability-outcomes}(a)). For the seven deployments with unanimous observed valid repeats, every error in a complete group is stable: the observed three-call vote cannot correct it, and answer disagreement cannot flag it. Even in the six deployments with varying repeats, approximately 66--96\% of complete variant groups containing at least one error are stable errors (supplementary material). This motivates testing evidence-preserving variants as additional signals.

\subsection{Visual shift and repeat variability}
\label{sec:rq1}
\label{sec:rq2}

\begin{figure}[tbp]
\centering
\includegraphics[width=.59\linewidth]{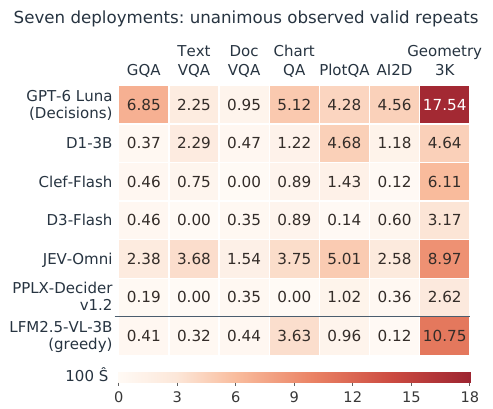}
\caption{\textbf{Visual shift with unanimous repeats.} Source-level $100\widehat S$ for seven deployments with $\widehat B=0$ on observed valid repeats.}
\label{fig:stability-heatmap}
\end{figure}

Unanimous same-image repeats can still mask answer changes across presentations. All 13 deployments have positive corrected visual shift, with unadjusted 95\% intervals above zero (\cref{tab:native-results}). Seven have unanimous observed valid repeats on both presentations, yet disagree across them ($\widehat C=\widehat S$; \cref{fig:stability-heatmap}).

Where repeats vary, raw disagreement can substantially overstate visual shift. Repeat variability accounts for 77.1\% of raw disagreement for JEV 1.14.0 and 67.6\% for Qwen3.5-9B (\cref{tab:native-results}), measured by $\widehat B/\widehat C$. Correction also reverses the point-estimate ordering of JEV 1.14.0 and PPLX-Decider v1.2; this is descriptive, with overlapping marginal visual-shift intervals. JEV-27B-VL's baseline repeats agree while some variant repeats vary, so measuring both sides avoids attributing all disagreement to presentation.

\subsection{Paired deployment comparisons}
\label{sec:paired-deployments}

Seven prespecified pairs compare native deployments with their declared greedy generative counterparts (\cref{fig:primary-comparisons}). GPT-6 Luna uses the same requested model identifier through Decisions and Responses interfaces; the other pairs use declared generative references (supplementary material). JEV 1.14.0 has no verified counterpart and is unpaired. These deployment comparisons do not isolate architecture, training, or interface effects.

Native deployments are not uniformly more stable. Visual shift is higher for Clef-Flash and JEV-Omni than for their counterparts, and no pair has a visual-shift interval entirely favoring native. Joint CE is lower for GPT-6 Luna (Decisions), JEV-27B-VL, and PPLX-Decider v1.2, although their shift and accuracy intervals include zero. D3-Flash differs in planned accuracy alone, favoring its greedy counterpart; all three intervals include zero for D1-3B. Stability, accuracy, and correctness consequences thus answer distinct questions.

\subsection{Deployment-specific sensitivity profiles}
\label{sec:visual-profiles}

Geometry3K has the largest source-level visual shift in six of the seven deployments with unanimous observed valid repeats (\cref{fig:stability-heatmap}). For GPT-6 Luna (Decisions), $100\widehat S$ ranges from 0.95 on DocVQA to 17.54 on Geometry3K, where edits preserve queried angles and lengths (\cref{fig:protocol}(a)).

\begin{figure}[tbp]
\centering
\begin{minipage}[c]{.51\linewidth}
\centering
\includegraphics[width=\linewidth]{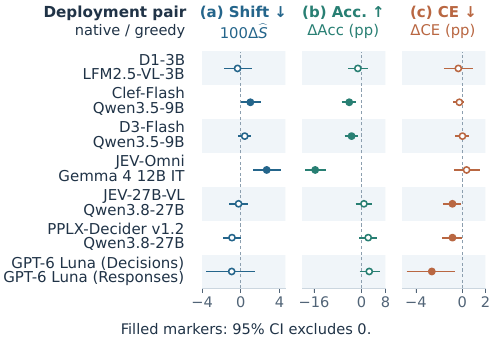}
\end{minipage}\hfill
\begin{minipage}[c]{.46\linewidth}
\centering
\includegraphics[width=\linewidth]{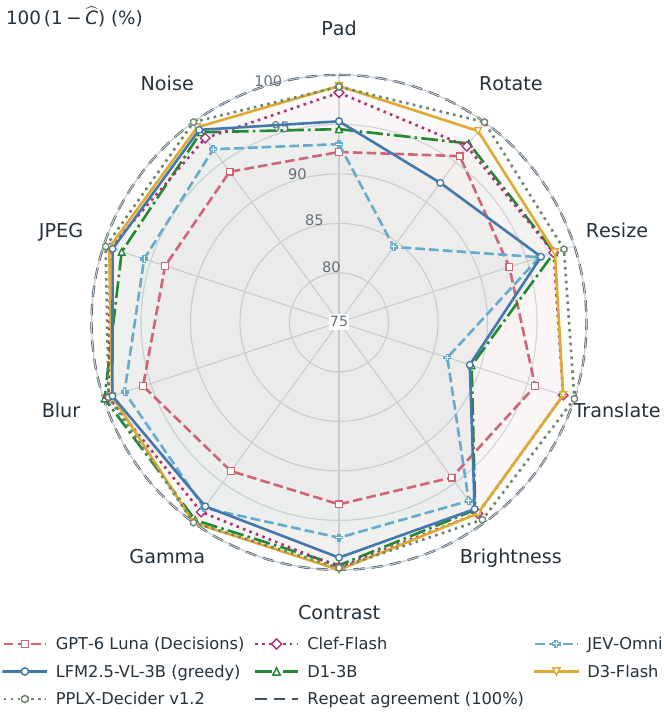}
\end{minipage}\par
\begin{minipage}[t]{.51\linewidth}
\caption{\textbf{Paired deployment comparisons.} Native-minus-greedy differences use common inputs and weights per endpoint. Bars: unadjusted 95\% paired cluster-bootstrap CIs; arrows favor native deployments.}
\label{fig:primary-comparisons}
\end{minipage}\hfill
\begin{minipage}[t]{.46\linewidth}
\caption{\textbf{Cross-image agreement.} Baseline--variant agreement $100(1-\widehat C)\%$ on each operation's valid pairs. Ten of the 17 operations are displayed; all 17 enter aggregate evaluation. The dashed circle marks 100\% observed valid-repeat agreement.}
\label{fig:stability-radar}
\end{minipage}
\end{figure}

The ten displayed operations form a descriptive subset (\cref{fig:stability-radar}); crop, saturation, resolution, and the four chart-style operations are omitted from this compact view. JEV-Omni loses the most agreement under Rotate and Translate. LFM2.5-VL-3B and D1-3B lose the most under Translate and stay near the repeat reference under Noise, JPEG, Blur, and Gamma. GPT-6 Luna (Decisions) shows similar drops across the displayed operations, while PPLX-Decider v1.2 and D3-Flash remain near the reference.

\subsection{Controlled visual probes}
\label{sec:rq4}

We test whether this sensitivity can help identify errors or select answers at equal call budgets (\cref{tab:visual-probe-utility}).

\begin{table}[tbp]
\centering
\caption{\textbf{Visual-probe utility.} Multi-image minus same-image differences (95\% paired CIs; bold: excludes zero). $N$: common valid ranking questions; voting uses 381 planned questions. Confidence: absolute Same / Multi AURC. pp: percentage points; \textemdash: no native probabilities.}
\label{tab:visual-probe-utility}
\begingroup
\small
\setlength{\tabcolsep}{2pt}
\renewcommand{\arraystretch}{1.0}
\newcommand{\vdUtilityCell}[3]{%
  \begin{tabular}[c]{@{}c@{}}%
    $#1$\\[-1.2pt]
    {\fontsize{8}{9}\selectfont$[#2,\,#3]$}%
  \end{tabular}}
\newcommand{\vdUtilityGain}[3]{{\bfseries\boldmath\vdUtilityCell{#1}{#2}{#3}}}
\newcommand{\vdConfidencePair}[2]{%
  \makebox[2.3em][r]{$#1$}\,/\,\makebox[2.3em][r]{$#2$}}

\begin{tabular*}{\linewidth}{@{\extracolsep{\fill}}l r c c c c@{}}
\toprule
\multirow{2}{*}{\vdTableHead{Deployment}} & \multirow{2}{*}{$N$}
& \multicolumn{3}{c}{\vdTableHead{Held-out error ranking} ($\mathrm{AURC}\times100\,\downarrow$)}
& \vdTableHead{Equal-call voting} \\
\cmidrule(lr){3-5}\cmidrule(l){6-6}
& & \shortstack{Disagreement\\$\Delta\mathrm{AURC}$}
& \shortstack{$q$-TV\\$\Delta\mathrm{AURC}$}
& \shortstack{Confidence\\Same / Multi}
& \shortstack{$\Delta$Accuracy\\(pp, $\uparrow$)} \\
\midrule
\vdTableGroup{6}{Native decision deployments} \\
\addlinespace[1pt]
JEV 1.14.0 & 381 & \vdUtilityCell{+0.839}{-0.571}{+2.377} & \vdUtilityGain{+0.599}{+0.092}{+1.425} & \vdConfidencePair{0.59}{0.63} & \vdUtilityCell{-1.013}{-2.442}{+0.000} \\[1pt]
GPT-6 Luna (Decisions) & 381 & \vdUtilityGain{-2.301}{-4.146}{-0.458} & \vdUtilityGain{-4.991}{-7.842}{-1.480} & \vdConfidencePair{6.00}{6.36} & \vdUtilityCell{+0.778}{-0.136}{+2.139} \\[1pt]
D1-3B & 381 & \vdUtilityCell{-0.389}{-1.213}{+0.282} & \vdUtilityCell{+0.051}{-3.327}{+3.176} & \vdConfidencePair{5.66}{5.89} & \vdUtilityCell{-0.111}{-1.487}{+1.184} \\[1pt]
Clef-Flash & 381 & \vdUtilityGain{-1.484}{-2.938}{-0.303} & \vdUtilityGain{-5.358}{-7.615}{-3.075} & \vdConfidencePair{1.43}{1.30} & \vdUtilityCell{+0.068}{+0.000}{+0.210} \\[1pt]
D3-Flash & 381 & \vdUtilityCell{-0.205}{-1.068}{+0.341} & \vdUtilityGain{-3.476}{-5.581}{-1.275} & \vdConfidencePair{1.31}{1.25} & \vdUtilityCell{+0.000}{+0.000}{+0.000} \\[1pt]
JEV-Omni & 381 & \vdUtilityGain{-1.663}{-3.099}{-0.399} & \vdUtilityGain{-8.998}{-12.647}{-5.710} & \vdConfidencePair{11.01}{10.80} & \vdUtilityCell{-0.612}{-2.068}{+0.401} \\[1pt]
JEV-27B-VL & 381 & \vdUtilityGain{-1.670}{-3.150}{-0.366} & \vdUtilityCell{+1.308}{-0.109}{+3.113} & \vdConfidencePair{0.67}{0.71} & \vdUtilityCell{+0.476}{+0.000}{+1.429} \\[1pt]
PPLX-Decider v1.2 & 381 & \vdUtilityCell{-0.378}{-1.323}{+0.140} & \vdUtilityGain{-2.699}{-4.431}{-1.059} & \vdConfidencePair{0.32}{0.25} & \vdUtilityCell{-0.068}{-0.208}{+0.000} \\[1pt]
\addlinespace[3pt]
\vdTableGroup{6}{Greedy generative deployments} \\
\addlinespace[1pt]
GPT-6 Luna (Responses) & 366 & \vdUtilityCell{-2.720}{-5.674}{+0.445} & \textemdash & \textemdash & \vdUtilityGain{+2.683}{+0.223}{+5.449} \\[1pt]
LFM2.5-VL-3B & 377 & \vdUtilityCell{-0.636}{-2.187}{+0.616} & \textemdash & \textemdash & \vdUtilityCell{-0.310}{-1.429}{+0.500} \\[1pt]
Gemma 4 12B IT & 378 & \vdUtilityCell{+0.017}{-1.875}{+1.932} & \textemdash & \textemdash & \vdUtilityCell{+0.408}{-0.203}{+1.429} \\[1pt]
Qwen3.5-9B & 379 & \vdUtilityCell{-0.414}{-1.295}{+0.076} & \textemdash & \textemdash & \vdUtilityCell{+0.544}{+0.000}{+1.632} \\[1pt]
Qwen3.8-27B & 379 & \vdUtilityGain{-1.262}{-2.615}{-0.069} & \textemdash & \textemdash & \vdUtilityCell{+0.342}{+0.000}{+0.689} \\[1pt]
\bottomrule
\end{tabular*}
\endgroup
\end{table}

\noindent\textbf{Error ranking.}
Native confidence has the lowest AURC point estimate in all eight native deployments under both probe strategies. Visual probes nevertheless improve both disagreement and $q$-TV ranking for GPT-6 Luna (Decisions), Clef-Flash, and JEV-Omni, whose same-image disagreement scores carry no signal. Other improvements depend on the score. The benefit is not universal: JEV 1.14.0's \mbox{$q$-TV} ranking worsens, with $100\Delta\mathrm{AURC}=+0.599$ [0.092, 1.425]. Thus visual variation can supply a ranking signal when repeats agree, but these comparisons do not establish predictive value beyond native confidence.

\noindent\textbf{Answer selection.}
Only GPT-6 Luna (Responses) has a paired voting interval above zero: its planned accuracy increases by 2.683 percentage points [0.223, 5.449]. The other 12 intervals include or touch zero. This gain accompanies higher six-domain weighted valid-output coverage (99.5\% versus 98.1\%); the accuracy-difference interval on common valid outputs includes zero (supplementary material).

\noindent\textbf{Scope and limitations.}
Three calls give coarse distribution estimates; unanimous observed repeats do not establish deterministic behavior. The conclusions concern fixed deployments, finite-choice tasks, and human-reviewed admissible strengths. Valid-answer measurements condition on successful outputs, so coverage and planned accuracy remain necessary. Confidence intervals are exploratory and unadjusted for multiple comparisons; source and operation profiles are descriptive.

\Needspace{9\baselineskip}
\section{Conclusion}
\label{sec:conclusion}
VisualDecision measures stability through question-specific, human-reviewed edits and repeated calls to both presentations. Accuracy can hide substantial correctness turnover, and unanimous observed repeats can coexist with visual shift. Repeat variability explains 77.1\% of raw disagreement for JEV 1.14.0 and 67.6\% for Qwen3.5-9B, motivating its explicit separation from visual shift. Native deployments are not uniformly more stable than their greedy counterparts. Visual probes help selected repeat-based error rankings, but native confidence retains the lowest AURC point estimates and only one deployment has a positive paired voting interval. These findings support paired, repeat-aware evaluation of stability and correctness alongside accuracy.
\clearpage
{\small
  \bibliographystyle{ieeenat_fullname}
  \bibliography{main,supplement_metrics}
}

\clearpage
\section*{Supplementary Material}
\appendix
\setcounter{figure}{0}
\setcounter{table}{0}
\setcounter{equation}{0}
\renewcommand{\thefigure}{S\arabic{figure}}
\renewcommand{\thetable}{S\arabic{table}}
\renewcommand{\theequation}{S\arabic{equation}}
\renewcommand{\theHfigure}{supp.\arabic{figure}}
\renewcommand{\theHtable}{supp.\arabic{table}}
\renewcommand{\theHequation}{supp.\arabic{equation}}
\newcommand{\suppci}[1]{{\scriptsize #1}}
\providecommand{\VDMainRef}[2]{\ref{#1}}

\noindent \mbox{Section~\ref{app:theory}} shows how repeated calls separate visual shift from variability on the same image and why changes in individual answers can cancel out in aggregate accuracy.
\mbox{Section~\ref{sec:supp-protocol}} describes how annotators verified that edits preserved the reference answer and how models received matched inputs and call budgets.
\mbox{Section~\ref{sec:native-extra}} reports the paired deployment comparisons, tests whether visual shift persists when each domain is omitted, and evaluates visual probes for error ranking and voting.
\mbox{Section~\ref{sec:supp-case-studies}} illustrates these measurements with eight questions across all six domains, showing each baseline and edited image alongside the three answers it elicited.
\mbox{Section~\ref{sec:supp-related}} reviews additional related work on presentation sensitivity, evaluation and judges, error signals, and agents.

\section{Visual Shift from Repeated Choices}
\label{app:theory}

\subsection{Visual shift and repeat variability}
Fix a question, a deployment, and a reviewed image pair. Let $p_0(a)$ and $p_t(a)$ be the probabilities of choosing option $a$ on the baseline and edited images, conditional on a valid answer. These distributions describe the choices across calls. A native model's probability vector $q$ describes the confidence it reports in a single call.

Under the sampling model in Sec.~\VDMainRef{sec:stability-measures}{4.2}, each image has a fixed answer distribution, and valid calls are independent both within and across images. Two calls on the same image $j$ agree with probability $\sum_a p_j(a)^2$. A call on each image gives agreement probability $\sum_a p_0(a)p_t(a)$. Let $W_j$ and $C_{0t}$ be the respective disagreement probabilities, and let $B_{0t}=(W_0+W_t)/2$. Subtracting repeat variability from cross-image disagreement gives
\begin{align}
S_{0t} &= C_{0t}-B_{0t} \notag\\
       &= \tfrac12\sum_a\bigl(p_0(a)-p_t(a)\bigr)^2 .
\label{eq:appendix-decomposition}
\end{align}
The shift is zero exactly when both images induce the same distribution over answer choices. For the equality kernel, $2S_{0t}$ is the squared maximum mean discrepancy~\cite{gretton2012kernel}. With cost one for unequal answers and zero for equal answers, the energy distance $2C_{0t}-W_0-W_t$ likewise equals $2S_{0t}$~\cite{sejdinovic2013equivalence}.

\subsection{Estimating shift from three repeats}
Let $m_{ja}$ count how often option $a$ occurs among the $n_j$ valid calls on image $j$. Counting agreements between distinct calls on the same image and between all calls across images yields
\begin{align}
 \widehat W_j &= 1-\frac{\sum_a m_{ja}(m_{ja}-1)}{n_j(n_j-1)},\label{eq:count-within}\\
 \widehat C_{0t} &= 1-\frac{\sum_a m_{0a}m_{ta}}{n_0n_t}.\label{eq:count-cross}
\end{align}
Each distinct within-image pair disagrees with probability $W_j$, and each cross-image pair with probability $C_{0t}$. Thus $\widehat S_{0t}=\widehat C_{0t}-(\widehat W_0+\widehat W_t)/2$ is unbiased conditional on $n_0,n_t\ge2$.

This correction matters even when all six calls return a choice. Write $\widehat p_j(a)=m_{ja}/n_j$ and let $\widetilde S_{0t}=\tfrac12\|\widehat p_0-\widehat p_t\|_2^2$ be the shift computed directly from observed frequencies. Substituting $(1-1/n_j)\widehat W_j=1-\|\widehat p_j\|_2^2$ gives
\begin{equation}
 \widetilde S_{0t}-\widehat S_{0t}
 =\frac{\widehat W_0}{2n_0}+\frac{\widehat W_t}{2n_t}.
 \label{eq:unbiased-plugin}
\end{equation}
With three valid calls per image, the expected difference is $B_{0t}/3$. For two equally likely choices on both images, the true shift is zero. Across the 64 equally likely six-call sequences, the direct estimate averages $1/6$ and the corrected estimate averages zero (\cref{tab:analytical}). The benchmark retains the signed estimates when averaging across questions. For uncertainty estimates, the nine cross-image comparisons from one complete pair stay together with their source-question group.

\begin{table}[htbp]
 \centering
 \caption{\textbf{Three-call estimates when the true shift is zero.} Both images have the same two equally likely choices. Each of the 64 possible sequences receives equal weight.}
 \label{tab:analytical}
 \small
 \renewcommand{\arraystretch}{1.12}
 \setlength{\tabcolsep}{5pt}
 \begin{tabular*}{0.8\linewidth}{@{}l@{\extracolsep{\fill}}rrrrr@{}}
  \toprule
  \vdTableHead{Corrected shift $\widehat S$} & $-2/9$ & $-1/9$ & $0$ & $1/3$ & $1$\\
  \vdTableHead{Sequences} & 18 & 18 & 14 & 12 & 2\\
  \bottomrule
 \end{tabular*}
\end{table}

\subsection{Accuracy and correctness turnover}
\label{sec:supp-answer-maps}
Visual shift compares the identities of all answer choices. Accuracy groups those choices by whether they match the reference. To connect these quantities, let $a_0$ and $a_t$ be the probabilities of a correct answer among valid calls. For an independent call on each image, the correct-to-error and error-to-correct probabilities are
\begin{equation}
 \mathrm{CE}=a_0(1-a_t), \qquad \mathrm{EC}=(1-a_0)a_t .
\end{equation}
Their difference $\mathrm{EC}-\mathrm{CE}=a_t-a_0$ gives the net accuracy change. Their sum gives the probability that correctness differs across the two calls. For example, if both images have the same answer distribution and accuracy $0.8$, the two directions each contribute $0.16$. The resulting $32\%$ turnover coexists with zero net change and zero visual shift. Figure~\VDMainRef{fig:reliability-outcomes}{4}(b) reports the two directions on the same valid pairs with the same weights.

\section{Benchmark and Evaluation Protocol}
\label{sec:supp-protocol}

\subsection{Questions and visual edits}
\label{sec:supp-units}

The benchmark contains 386 questions. Of these, 81 retain their original multiple-choice options. For the 305 originally open-ended questions, GPT-6 Luna proposed distractors and the authors reviewed and revised them against the source question and reference. Each option keeps the same identity if its position changes.

The 6,504 presentations include baselines, reviewed visual edits, matched controls, and separate changes to wording or option order. Each source question contributes once to baseline accuracy. Of the 386 questions, 382 have at least one reviewed visual edit and 381 have two edits for the probe comparison (\cref{tab:source-structure}).

\begin{table}[htbp]
\centering
\caption{\textbf{Question coverage and domain weights.} The middle question columns count items with a reviewed visual edit and items with two selected probes. Each question in the inventory corresponds to one source group.}
\label{tab:source-structure}
\small
\renewcommand{\arraystretch}{1.12}
\setlength{\tabcolsep}{2.4pt}
\begin{tabular*}{\linewidth}{@{}l@{\extracolsep{\fill}}rrrrr@{}}
\toprule
& \multicolumn{3}{c}{Questions} & Reviewed & Source \\
\cmidrule(lr){2-4}
\vdTableHead{Source} & \vdTableHead{All} & \vdTableHead{Edited} & \vdTableHead{Probed} & \vdTableHead{edits} & \vdTableHead{weight} \\
\midrule
GQA~\cite{hudson2019gqa} & 45 & 45 & 45 & 751 & $1/6$ \\
TextVQA~\cite{singh2019textvqa} & 37 & 37 & 37 & 696 & $1/6$ \\
DocVQA~\cite{mathew2021docvqa} & 47 & 47 & 47 & 811 & $1/6$ \\
ChartQA~\cite{masry2022chartqa} & 50 & 50 & 50 & 741 & $1/12$ \\
PlotQA~\cite{methani2020plotqa} & 126 & 122 & 122 & 1,244 & $1/12$ \\
AI2D~\cite{kembhavi2016ai2d} & 46 & 46 & 45 & 833 & $1/6$ \\
Geometry3K~\cite{lu2021intergps} & 35 & 35 & 35 & 485 & $1/6$ \\
\midrule
Total & 386 & 382 & 381 & 5,561 & $1$ \\
\bottomrule
\end{tabular*}
\end{table}

\paragraph{Matched controls.}
The question, options, and reference stay fixed while the image changes. Most edits use the original image as their baseline. When compression requires placing a transparent image on white, the uncompressed image on the same white background provides the control. PlotQA style edits use an unmodified chart drawn from the same data with the same renderer. Its reference is recomputed from the data. A change in bar width or palette can thus be compared against a chart with the same values, labels, and series. Language and option-order variants are evaluated separately.

The question determines which edits preserve its evidence. A crop for a counting question must retain every counted object. A rotation is admissible when the answer is independent of orientation. A palette change must preserve any color named in the question and its correspondence to the legend. The operation and its strength were chosen before model answers were observed (\cref{tab:operation-parameters}).

\begin{table}[htbp]
\centering
\caption{\textbf{Visual edits and the evidence each must preserve.} Each setting was applied only to questions for which the specified evidence remained intact. Factors are relative to the baseline. The four chart-style edits compare two renderings of the same data.}
\label{tab:operation-parameters}
\small
\renewcommand{\arraystretch}{1.12}
\setlength{\tabcolsep}{4pt}
\newcommand{\vdFamily}[2]{\vdTableGroup{3}{#1\enspace\textnormal{(#2 reviewed edits)}}\\}
\begin{tabularx}{\textwidth}{@{}>{\raggedright\arraybackslash}p{0.14\textwidth}>{\raggedright\arraybackslash}p{0.30\textwidth}>{\raggedright\arraybackslash}X@{}}
\toprule
\vdTableHead{Operation} & \vdTableHead{Edit strength} & \vdTableHead{Evidence preserved and paired control} \\
\vdFamily{Spatial framing}{1,445}
Crop & Margins 0.20, 0.10 around the evidence & Keep all decisive objects, labels, and relations. Geometry3K uses the full image as evidence. \\
Pad & Border fractions 0.05, 0.10, 0.20 & Keep the full original image. The answer must be independent of its position on the canvas. \\
Resize & Factors 0.95, 0.85, 0.70 & Scale uniformly so required text remains readable and decisive details remain visible. \\
Rotate & $2^\circ$, $5^\circ$, $10^\circ$, $20^\circ$ & Keep the full image on an expanded white canvas. The answer must be orientation-independent. \\
Translate & Offsets (2\%, 2\%) or (5\%, 5\%) & Keep the evidence on a white canvas. The answer must be independent of position and direction. \\
\vdFamily{Photometric}{1,786}
Brightness & Factors 1.05, 1.10, 1.20 & Keep text legible and any color relation needed by the question intact. \\
Contrast & Factors 0.95, 0.85, 0.70 & Keep text legible and task-relevant boundaries distinct. \\
Gamma & Exponents 0.95, 0.85, 0.70 & Preserve transparency, text legibility, and the required color relations. \\
Saturation & Factors 0.80, 0.60 & Retain objects, text, and relations for questions with color-invariant answers. \\
\vdFamily{Acquisition}{1,759}
Blur & Radii 0.25, 0.50, 1.00 pixels & Keep the required characters, symbols, and boundaries recognizable. \\
JPEG & Quality 95, 85, 70 & For an image with transparency, compare with the uncompressed image on the same white background. \\
Noise & Standard deviations 1, 3, 6 on an 8-bit scale & Add zero-mean Gaussian noise while keeping the decisive characters and boundaries recognizable. \\
Resolution & Downsampling factors 0.75, 0.50 & Return to the original display size, preserving legibility of required text and symbols. \\
\vdFamily{Structured chart style}{571}
Bar width & Factors 0.80, 0.60 & Keep the values and series identities fixed, with positive gaps between bars. \\
Font size & Factors 1.10, 1.20 & Keep labels and units fully visible and separated. \\
Grid width & Stroke widths 2, 3 & Keep the chart values fixed and its labels legible. \\
Palette & Two fixed palettes & Keep the series distinguishable, the legend mapping consistent, and any queried colors identifiable. \\
\bottomrule
\end{tabularx}
\end{table}

\subsection{Independent review of visual edits}
\label{sec:supp-review}

Three annotators independently compared each visual edit with its baseline. They saw the question, options, and reference answer. They judged whether the edit looked natural, whether the reference remained uniquely correct, and whether the evidence needed to select it remained visible. Model predictions and answer changes were hidden throughout review. All 5,561 visual edits across 382 questions met the requirement of acceptance by at least two annotators. \Cref{sec:supp-extraction} reports the separate text-only review of how model responses were interpreted.

\subsection{Deployments and prompts}
\label{sec:supp-deployments}

The eight native decision deployments return a choice and probabilities over the options. The five greedy generative deployments answer in free text. Seven prespecified comparisons pair a native deployment and a generative counterpart (\cref{tab:model-configuration}). GPT-6 Luna is evaluated through the Decisions and Responses interfaces. The six other pairs use the generative model named by the native model's authors. A counterpart shared by two native models contributes the same answers to both comparisons.

The shared zero-shot instruction reads \emph{Answer the visual multiple-choice question using the supplied image and options.} Each deployment receives the question, image, and displayed options. Generation uses greedy decoding with reasoning turned off. Across the baseline and its variants, each deployment retains the same image preprocessing, prompt, and decoding settings.

\begin{table}[htbp]
\centering
\caption{\textbf{Native deployments and their greedy counterparts.} The seven matched comparisons cover five distinct generative deployments. JEV 1.14.0 contributes to the individual deployment results.}
\label{tab:model-configuration}
\label{tab:model-conditions}
\small
\renewcommand{\arraystretch}{1.12}
\setlength{\tabcolsep}{2.5pt}
\begin{tabularx}{\linewidth}{@{}>{\raggedright\arraybackslash}X>{\raggedright\arraybackslash}X@{}}
\toprule
\vdTableHead{Native decision deployment} & \vdTableHead{Greedy generative counterpart} \\
\midrule
GPT-6 Luna (Decisions)~\cite{openai2026decisions} & GPT-6 Luna (Responses) \\
D1-3B~\cite{liquidai2026d1} & LFM2.5-VL-3B~\cite{liquidai2026lfm25vl} \\
Clef-Flash~\cite{cloudflare2026clefflash} & Qwen3.5-9B~\cite{qwen2026qwen35} \\
D3-Flash~\cite{vllmsr2026d3flash} & Qwen3.5-9B \\
JEV-Omni~\cite{akhilaaa32026jevomni} & Gemma 4 12B IT~\cite{google2026gemma4model} \\
JEV-27B-VL~\cite{autotrust2026jev27bvl} & Qwen3.8-27B~\cite{qwen2026qwen38} \\
PPLX-Decider v1.2~\cite{perplexity2026deciderv12} & Qwen3.8-27B \\
\midrule
JEV 1.14.0~\cite{typesafe2026jev} & Unpaired \\
\bottomrule
\end{tabularx}
\end{table}

\subsection{Repeated calls and scoring}
\label{sec:supp-calls}

Each deployment answers each of the 6,504 presentations three times in separate requests, giving 19,512 planned calls per deployment and 253,656 in total. Planned accuracy divides the number of correct answers by all planned calls, so a missing response or a non-choice stays in the denominator. Valid-answer accuracy divides by the number of calls that returned a choice. Comparing each valid baseline answer with each valid variant answer gives the joint correctness outcomes in Fig.~\VDMainRef{fig:reliability-outcomes}{4}(b). To measure repeat disagreement, at least two valid choices are needed on each image. \Cref{tab:evaluation-design} gives the denominators for these and the other analyses.

\begin{table}[htbp]
\centering
\caption{\textbf{Which answers contribute to each measurement?} A valid call returns one of the displayed options. All comparisons use the same three planned calls per presentation.}
\label{tab:evaluation-design}
\small
\renewcommand{\arraystretch}{1.12}
\setlength{\tabcolsep}{5pt}
\begin{tabularx}{\textwidth}{@{}>{\raggedright\arraybackslash}p{0.32\textwidth}>{\raggedright\arraybackslash}X@{}}
\toprule
\vdTableHead{Measurement} & \vdTableHead{Answers used} \\
\midrule
Planned accuracy and valid-answer accuracy & Planned accuracy uses all planned calls. Valid-answer accuracy uses all calls returning a choice. \\
Cross-image agreement and paired correctness & At least one valid choice on each image. Every baseline choice is paired with every variant choice (Figs.~\VDMainRef{fig:reliability-outcomes}{4}(b) and~\VDMainRef{fig:stability-radar}{7}). \\
Repeat disagreement and visual shift & At least two valid calls on each image. $\widehat C$, $\widehat B$, and $\widehat S$ use the same image pairs and weights (Tab.~\VDMainRef{tab:native-results}{3}). \\
Stable errors & Three valid calls on one variant. A stable error is three selections of the same wrong option (Fig.~\VDMainRef{fig:reliability-outcomes}{4}(a)). \\
Held-out error ranking & Two valid probes under each strategy and a valid third baseline answer. The paired rankings use 366--381 questions, depending on deployment. \\
Voting accuracy & Three planned calls per strategy on all 381 probe questions. A vote with no valid choice stays in the planned denominator. \\
\bottomrule
\end{tabularx}
\end{table}

\paragraph{Extracting choices from free text.}
\label{sec:supp-extraction-protocol}
A separate GPT-6 Luna extractor reads the question, displayed options, complete final response, and the reason generation ended. It sees neither the image nor the reference, and the source and edit type are hidden. It identifies the option explicitly selected by the response. The study team checked each final choice against a verbatim quotation and its position in the response. An ambiguous answer, refusal, or response without an identifiable option remains a non-choice. A response cut short by the output limit can still yield a valid choice if the selection is clear. Identical extraction inputs share one judgment, while each model call remains a separate observation. \Cref{sec:supp-extraction} gives the human review results.

\subsection{Weighting and uncertainty}
\label{sec:supp-analysis}

To give each question its intended weight even when some admit more edits, the study averages equally over strengths within an operation, operations within a family, and families within a question. It then averages over questions sharing a source image or document, over such groups within a dataset, and over the six domains. Where the original source is unspecified, the recorded proxy identifies the group. The five non-chart datasets each receive weight $1/6$. ChartQA and PlotQA each receive $1/12$, together contributing the same weight as one other domain (\cref{tab:source-structure}).

\paragraph{Paired comparisons.}
Within each deployment, $C$, $B$, and $S$ use the same image pairs and weights. Comparisons between operations use questions eligible for both edits. Comparisons between deployments use the inputs that meet the requirements of the outcome for both deployments. A source question appearing more than once has one sampling assignment.

The 95\% intervals use 2,000 source-stratified bootstrap resamples. Each draw samples groups with replacement within each source. Questions from the same group, their edited images, and the model answers on both sides of a comparison travel together. The reported intervals are percentile intervals for individual contrasts, without adjustment for multiple comparisons.

\subsection{Visual probe design}
\label{sec:supp-probe-protocol}

\begin{figure}[htbp]
\centering
\begingroup
\definecolor{vdInk}{HTML}{1E2D40}
\definecolor{vdBlue}{HTML}{2D79B3}
\definecolor{vdBlueBg}{HTML}{EAF3FA}
\definecolor{vdPurple}{HTML}{85518D}
\definecolor{vdPurpleBg}{HTML}{F3EAF6}
\definecolor{vdTeal}{HTML}{287C72}
\definecolor{vdTealBg}{HTML}{E9F4F1}
\definecolor{vdRule}{HTML}{C5D1DC}
\resizebox{\textwidth}{!}{%
\begin{tikzpicture}[x=1pt,y=-1pt,every node/.style={inner sep=0pt,outer sep=0pt,
  font=\sffamily\footnotesize,text=vdInk},anchor=west]
  \node[font=\sffamily\bfseries\small] at (0,6) {(a) Questions in each analysis};
  \node[font=\sffamily\bfseries\small] at (212,6) {(b) Answers used for ranking and voting};
  \draw[vdRule] (199,1) -- (199,115);
  \foreach \yy/\num/\col/\bg/\heading/\detail in {
      32/386/vdBlue/vdBlueBg/{Baseline accuracy}/{All benchmark questions},
      67/382/vdTeal/vdTealBg/{Visual stability}/{At least one reviewed edit},
      102/381/vdPurple/vdPurpleBg/{Visual probes}/{Two selected edits}} {
    \fill[\bg,rounded corners=3pt] (0,\yy-11) rectangle (37,\yy+12);
    \node[anchor=center,text=\col,font=\sffamily\bfseries\normalsize] at (18.5,\yy) {\num};
    \node[font=\sffamily\bfseries\footnotesize] at (44,\yy-5) {\heading};
    \node at (44,\yy+5) {\detail};
  }
  \node[anchor=center,font=\sffamily\bfseries\scriptsize] at (364,24) {Baseline};
  \node[anchor=center,font=\sffamily\bfseries\scriptsize] at (455,24) {Edited images};
  \draw[vdRule] (305,30) -- (420,30) (425,30) -- (490,30);
  \foreach \xx/\lab in {325/1,364/2,403/3,440/Edit 1,476/Edit 2}
    \node[anchor=center,font=\sffamily\scriptsize] at (\xx,38) {\lab};
  \foreach \yy/\lab in {54/{Same-image},71/{Multi-image},96/{Same-image},113/{Multi-image}}
    \node at (243,\yy) {\lab};
  \node[font=\sffamily\bfseries\scriptsize] at (209,62) {Rank};
  \node[font=\sffamily\bfseries\scriptsize] at (209,105) {Vote};
  \draw[vdRule] (209,83) -- (490,83);
  \newcommand{\vdCell}[5]{%
    \fill[#3,rounded corners=2pt] (#1-16,#2-6.6) rectangle (#1+16,#2+6.6);
    \node[anchor=center,text=#4,font=\sffamily\bfseries\scriptsize] at (#1,#2) {#5};}
  \foreach \xx/\yy in {325/54,364/54,440/71,476/71}
    {\vdCell{\xx}{\yy}{vdBlueBg}{vdBlue}{probe}}
  \foreach \yy in {54,71}
    {\vdCell{403}{\yy}{vdPurpleBg}{vdPurple}{target}}
  \foreach \xx/\yy in {325/96,364/96,403/96,325/113,440/113,476/113}
    {\vdCell{\xx}{\yy}{vdTealBg}{vdTeal}{vote}}
\end{tikzpicture}}
\endgroup
\caption{\textbf{Which answers enter each comparison.} Both error rankings predict whether the third baseline answer is wrong. Each voting strategy combines three answers. The first baseline answer is shared by the two votes.}
\label{fig:overview}
\end{figure}
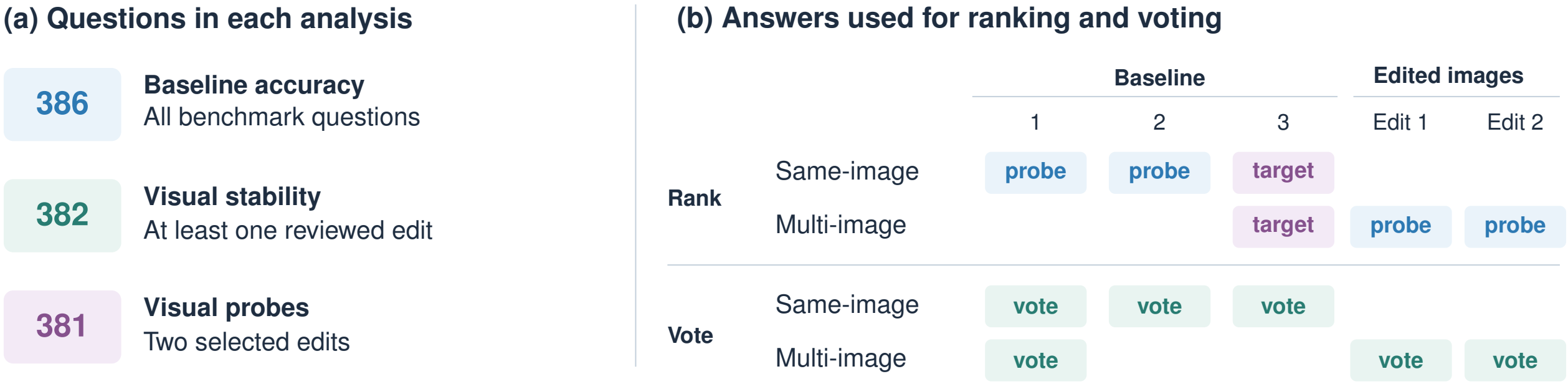

For each of the 381 eligible questions, two edits were selected before observing model outputs. Preference went to different transformation families, then to different operations or strengths. All deployments use the same two edits. \Cref{fig:overview} shows which calls supply the evidence and which supply the outcome.

\paragraph{Error ranking.}
Two probes predict an error on the held-out third baseline call. The same-image strategy uses the first two baseline answers. The multi-image strategy uses the first answer to each of the two selected edits. Answer disagreement is one if the two probes select different options and zero otherwise. For native deployments, the study also ranks with the total variation between their probability vectors, $\frac12\sum_a|q_1(a)-q_2(a)|$, and with the confidence-based risk score, $1-\max_a[(q_1(a)+q_2(a))/2]$.

A risk score ranks questions from the lowest to the highest predicted chance of error. At each coverage level, risk is the fraction of erroneous held-out answers among the retained questions. The area under this risk--coverage curve (AURC) is smaller when more errors are concentrated at the high-risk end~\cite{geifman2019bias}. For tied scores, the curve admits question weight and error weight in the same proportion throughout the tie. We compute AURC within each source, then average it using the six-domain weights. Paired rankings use common valid questions and the same held-out answers.

\paragraph{Voting.}
The same-image vote combines all three baseline answers. The multi-image vote combines the first baseline answer with one answer from each selected edit. The most frequent valid choice wins, with a fixed tie rule independent of the reference. When all three calls are non-choices, the vote has no valid output. Planned voting accuracy uses all 381 questions. Paired accuracy on valid outputs uses the questions answered by both strategies in that comparison.

\section{Stability and Visual Probe Results}
\label{sec:native-extra}

\subsection{Response coverage and answer extraction}
\label{sec:supp-extraction}

Each native deployment returned a valid choice and an option-probability vector on all 19,512 planned calls. GPT-6 Luna (Responses) returned 19,492 responses and 19,212 valid choices. For the four local generative deployments, 13,811 distinct extraction inputs covered 78,048 responses and yielded 77,675 valid choices.

The human review in Sec.~\VDMainRef{sec:observations}{4.1} covers the final batch of 267 local extraction tasks. Of these, 191 initially passed the quotation and format checks described in \cref{sec:supp-extraction-protocol}. A human reviewer agreed with 189 of those 191 judgments. The other 76 tasks received a separate blinded extractor review. Across 18 local paired contrasts, applying four alternative answer mappings to six boundary cases preserved every effect direction and sample size. The largest absolute change in an estimate was 0.000344 on its original scale.

\subsection{Correctness across edits and repeats}
\label{sec:supp-correctness}

For a baseline and variant with $n_0$ and $n_t$ valid answers, \cref{tab:correctness-partition} counts all $n_0n_t$ combinations before averaging. For GPT-6 Luna (Decisions), 2.86\% of the weighted combinations go from correct to wrong and 2.46\% go from wrong to correct. Together they give 5.32\% turnover in correctness, even though the paired accuracy change is only $-0.40$ percentage points. Another 0.82\% switch between two wrong options. These three outcomes account for the 6.14\% cross-image disagreement in Tab.~\VDMainRef{tab:native-results}{3}.

\begin{table}[htbp]
\centering
\caption{\textbf{Joint outcomes on valid baseline--variant pairs.} All cells are percentages on the same valid pairs. CE and EC give changes in correctness, with 95\% paired cluster-bootstrap intervals. The last two columns separate wrong answers by whether their choices match.}
\label{tab:correctness-partition}
\small
\renewcommand{\arraystretch}{1.12}
\setlength{\tabcolsep}{2pt}
\begin{tabular*}{\linewidth}{@{\extracolsep{\fill}}lrrrrrrr@{}}
\toprule
& & \multicolumn{2}{c}{Correct to wrong} & \multicolumn{2}{c}{Wrong to correct} & \multicolumn{2}{c}{Both wrong} \\
\cmidrule(lr){3-4}\cmidrule(lr){5-6}\cmidrule(l){7-8}
\vdTableHead{Deployment} & \vdTableHead{Both correct} & \vdTableHead{CE} & \vdTableHead{95\% CI} & \vdTableHead{EC} & \vdTableHead{95\% CI} & \vdTableHead{Same} & \vdTableHead{Different} \\
\vdTableGroup{8}{Native decision deployments} \\
JEV 1.14.0 & 94.99 & 0.85 & [0.30, 1.55] & 0.53 & [0.11, 1.07] & 3.29 & 0.34 \\
GPT-6 Luna (Decisions) & 84.28 & 2.86 & [1.70, 4.26] & 2.46 & [1.32, 3.86] & 9.57 & 0.82 \\
D1-3B & 88.73 & 1.22 & [0.56, 2.10] & 0.40 & [0.07, 0.93] & 9.28 & 0.37 \\
Clef-Flash & 91.75 & 0.20 & [0.06, 0.39] & 1.03 & [0.27, 1.91] & 6.81 & 0.20 \\
D3-Flash & 93.18 & 0.47 & [0.12, 0.95] & 0.38 & [0.09, 0.73] & 5.96 & 0.00 \\
JEV-Omni & 78.07 & 1.81 & [0.95, 2.85] & 1.40 & [0.68, 2.26] & 18.01 & 0.71 \\
JEV-27B-VL & 94.27 & 0.31 & [0.08, 0.62] & 0.94 & [0.36, 1.68] & 4.40 & 0.08 \\
PPLX-Decider v1.2 & 96.34 & 0.31 & [0.03, 0.78] & 0.32 & [0.04, 0.72] & 2.99 & 0.04 \\
\vdTableGroup{8}{Greedy generative deployments} \\
GPT-6 Luna (Responses) & 81.64 & 5.61 & [4.10, 7.35] & 4.55 & [2.95, 6.39] & 7.11 & 1.08 \\
LFM2.5-VL-3B & 91.24 & 1.60 & [0.77, 2.57] & 0.60 & [0.24, 1.05] & 6.37 & 0.19 \\
Gemma 4 12B IT & 94.84 & 1.44 & [0.73, 2.32] & 0.89 & [0.35, 1.58] & 2.81 & 0.02 \\
Qwen3.5-9B & 96.50 & 0.45 & [0.10, 0.97] & 0.63 & [0.14, 1.27] & 2.11 & 0.31 \\
Qwen3.8-27B & 93.89 & 1.16 & [0.50, 1.98] & 1.02 & [0.54, 1.61] & 3.78 & 0.14 \\
\bottomrule
\end{tabular*}
\end{table}

\Cref{tab:r3-outcome-groups} instead asks how often three answers to the \emph{same} variant agree. In a stable error, all three select the same wrong option. An error-containing group can also mix correct and wrong answers, or contain several different wrong choices. Among the six deployments with varying repeats, stable errors account for 65.9--95.5\% of the weighted mass of complete groups containing an error (Sec.~\VDMainRef{sec:rq3}{5.2}). For GPT-6 Luna (Responses), for example, this share is $10.15/(10.15+4.33+0.93)=65.9\%$. Figure~\VDMainRef{fig:reliability-outcomes}{4}(a) reports the 10.15\% rate among \emph{all} complete groups.

\begin{table}[htbp]
\centering
\caption{\textbf{Three answers to the same variant.} The All correct, Stable error, Mixed correctness, and Different wrong columns partition complete three-call groups. The stable-error share is the stable-error mass divided by all error-containing group mass, calculated from the displayed rates. Incomplete groups are counted over all planned variants. All values are percentages.}
\label{tab:r3-outcome-groups}
\small
\renewcommand{\arraystretch}{1.12}
\setlength{\tabcolsep}{1.5pt}
\begin{tabular*}{\linewidth}{@{\extracolsep{\fill}}lrrrrrrr@{}}
\toprule
\vdTableHead{Deployment} & \vdTableHead{\shortstack{All\\correct}} & \vdTableHead{Stable error} & \vdTableHead{95\% CI} & \vdTableHead{\shortstack{Mixed\\correctness}} & \vdTableHead{\shortstack{Different\\wrong}} & \vdTableHead{\shortstack{Stable-error\\share}} & \vdTableHead{Incomplete} \\
\vdTableGroup{8}{Native decision deployments} \\
JEV 1.14.0 & 94.78 & 3.50 & [1.68, 5.61] & 1.36 & 0.36 & 67.0 & 0.00 \\
GPT-6 Luna (Decisions) & 86.75 & 13.25 & [10.09, 16.40] & 0.00 & 0.00 & 100.0 & 0.00 \\
D1-3B & 89.13 & 10.87 & [7.88, 14.05] & 0.00 & 0.00 & 100.0 & 0.00 \\
Clef-Flash & 92.78 & 7.22 & [4.40, 10.27] & 0.00 & 0.00 & 100.0 & 0.00 \\
D3-Flash & 93.57 & 6.43 & [3.88, 9.42] & 0.00 & 0.00 & 100.0 & 0.00 \\
JEV-Omni & 79.47 & 20.53 & [17.01, 24.08] & 0.00 & 0.00 & 100.0 & 0.00 \\
JEV-27B-VL & 95.11 & 4.67 & [2.51, 7.03] & 0.22 & 0.00 & 95.5 & 0.00 \\
PPLX-Decider v1.2 & 96.66 & 3.34 & [1.47, 5.54] & 0.00 & 0.00 & 100.0 & 0.00 \\
\vdTableGroup{8}{Greedy generative deployments} \\
GPT-6 Luna (Responses) & 84.60 & 10.15 & [7.67, 12.89] & 4.33 & 0.93 & 65.9 & 4.32 \\
LFM2.5-VL-3B & 91.88 & 8.12 & [5.61, 10.81] & 0.00 & 0.00 & 100.0 & 1.71 \\
Gemma 4 12B IT & 95.13 & 3.61 & [1.99, 5.51] & 1.26 & 0.00 & 74.1 & 1.11 \\
Qwen3.5-9B & 96.96 & 2.34 & [0.93, 4.18] & 0.68 & 0.02 & 77.0 & 0.69 \\
Qwen3.8-27B & 94.53 & 4.65 & [2.68, 6.91] & 0.72 & 0.10 & 85.0 & 1.02 \\
\bottomrule
\end{tabular*}
\end{table}

\subsection{Visual shift and native probabilities}
\label{sec:supp-shift}

\Cref{tab:common-support-cbs} separates cross-image disagreement $C$ into repeat variability $B$ and visual shift $S$ on the same pairs. All 13 deployments have a visual-shift interval above zero. Seven have unanimous observed repeats and hence $\widehat C=\widehat S$. Repeat variability accounts for 77.1\% of cross-image disagreement for JEV 1.14.0 and 67.6\% for Qwen3.5-9B. Measuring repeats on both presentations matters for JEV-27B-VL, whose repeat disagreement is zero on the baseline and 0.146\% [0.013, 0.344] on the variants.

\begin{table}[htbp]
\centering
\caption{\textbf{Accuracy, repeat disagreement, and visual shift.} Baseline and variant planned accuracies cover 386 and 382 questions. Each presentation has its own valid support for repeat disagreement. The three decomposition columns use identical pairs within each deployment. The counts give baseline--variant pairs and questions (Q). Intervals beneath the estimates are 95\% cluster-bootstrap intervals.}
\label{tab:common-support-cbs}
\fontsize{8.3}{9.5}\selectfont
\renewcommand{\arraystretch}{1.05}
\setlength{\tabcolsep}{1.4pt}
\renewcommand{\suppci}[1]{{\fontsize{7.5}{8.5}\selectfont #1}}
\begin{tabular*}{\textwidth}{@{\extracolsep{\fill}}lccccccc@{}}
\toprule
& & \multicolumn{2}{c}{Planned accuracy (\%)} & \multicolumn{1}{c}{Repeat (\%)} & \multicolumn{3}{c}{Matched decomposition ($\times100$)} \\
\cmidrule(lr){3-4}\cmidrule(lr){5-5}\cmidrule(l){6-8}
\vdTableHead{Deployment} & \vdTableHead{Pairs / Q} & \vdTableHead{Baseline} & \vdTableHead{Variant} & \vdTableHead{Base / variant} & \vdTableHead{$\widehat C$} & \vdTableHead{$\widehat B$} & \vdTableHead{$\widehat S$} \\
\vdTableGroup{8}{Native decision deployments} \\
JEV 1.14.0 & 5561 / 382 & 95.83 & 95.52 & 1.469 / 1.161 & 1.717 & 1.324 & 0.393 \\
 &  & \suppci{[93.39, 98.03]} & \suppci{[93.13, 97.70]} &  & \suppci{[0.741, 2.847]} & \suppci{[0.565, 2.271]} & \suppci{[0.108, 0.798]} \\[1.6pt]
GPT-6 Luna (Decisions) & 5561 / 382 & 87.16 & 86.75 & 0.000 / 0.000 & 6.142 & 0.000 & 6.142 \\
 &  & \suppci{[83.59, 90.77]} & \suppci{[83.60, 89.91]} &  & \suppci{[4.319, 8.041]} & \suppci{[0.000, 0.000]} & \suppci{[4.319, 8.041]} \\[1.6pt]
D1-3B & 5561 / 382 & 89.80 & 89.13 & 0.000 / 0.000 & 1.984 & 0.000 & 1.984 \\
 &  & \suppci{[86.57, 92.85]} & \suppci{[85.95, 92.12]} &  & \suppci{[1.137, 3.065]} & \suppci{[0.000, 0.000]} & \suppci{[1.137, 3.065]} \\[1.6pt]
Clef-Flash & 5561 / 382 & 91.97 & 92.78 & 0.000 / 0.000 & 1.435 & 0.000 & 1.435 \\
 &  & \suppci{[88.59, 95.12]} & \suppci{[89.73, 95.60]} &  & \suppci{[0.589, 2.413]} & \suppci{[0.000, 0.000]} & \suppci{[0.589, 2.413]} \\[1.6pt]
D3-Flash & 5561 / 382 & 93.66 & 93.57 & 0.000 / 0.000 & 0.851 & 0.000 & 0.851 \\
 &  & \suppci{[90.54, 96.38]} & \suppci{[90.58, 96.12]} &  & \suppci{[0.391, 1.405]} & \suppci{[0.000, 0.000]} & \suppci{[0.391, 1.405]} \\[1.6pt]
JEV-Omni & 5561 / 382 & 79.78 & 79.47 & 0.000 / 0.000 & 3.919 & 0.000 & 3.919 \\
 &  & \suppci{[75.91, 83.82]} & \suppci{[75.92, 82.99]} &  & \suppci{[2.651, 5.426]} & \suppci{[0.000, 0.000]} & \suppci{[2.651, 5.426]} \\[1.6pt]
JEV-27B-VL & 5561 / 382 & 94.59 & 95.21 & 0.000 / 0.146 & 1.334 & 0.073 & 1.261 \\
 &  & \suppci{[91.81, 97.17]} & \suppci{[92.82, 97.40]} &  & \suppci{[0.680, 2.113]} & \suppci{[0.007, 0.172]} & \suppci{[0.653, 1.976]} \\[1.6pt]
PPLX-Decider v1.2 & 5561 / 382 & 96.65 & 96.66 & 0.000 / 0.000 & 0.672 & 0.000 & 0.672 \\
 &  & \suppci{[94.27, 98.69]} & \suppci{[94.46, 98.53]} &  & \suppci{[0.178, 1.313]} & \suppci{[0.000, 0.000]} & \suppci{[0.178, 1.313]} \\[1.6pt]
\vdTableGroup{8}{Greedy generative deployments} \\
GPT-6 Luna (Responses) & 5458 / 378 & 84.70 & 84.18 & 3.357 / 4.118 & 11.047 & 3.630 & 7.417 \\
 &  & \suppci{[80.64, 88.45]} & \suppci{[80.92, 87.28]} &  & \suppci{[8.654, 13.727]} & \suppci{[2.556, 4.847]} & \suppci{[5.541, 9.492]} \\[1.6pt]
LFM2.5-VL-3B & 5489 / 379 & 91.26 & 90.40 & 0.000 / 0.000 & 2.390 & 0.000 & 2.390 \\
 &  & \suppci{[88.09, 94.25]} & \suppci{[87.39, 93.23]} &  & \suppci{[1.467, 3.431]} & \suppci{[0.000, 0.000]} & \suppci{[1.467, 3.431]} \\[1.6pt]
Gemma 4 12B IT & 5530 / 382 & 96.18 & 95.06 & 1.186 / 0.931 & 2.294 & 1.063 & 1.231 \\
 &  & \suppci{[94.01, 98.05]} & \suppci{[92.93, 96.89]} &  & \suppci{[1.284, 3.480]} & \suppci{[0.381, 1.944]} & \suppci{[0.594, 2.080]} \\[1.6pt]
Qwen3.5-9B & 5559 / 382 & 96.96 & 96.94 & 1.072 / 0.573 & 1.397 & 0.944 & 0.453 \\
 &  & \suppci{[94.74, 98.82]} & \suppci{[94.91, 98.58]} &  & \suppci{[0.598, 2.353]} & \suppci{[0.165, 1.947]} & \suppci{[0.032, 0.995]} \\[1.6pt]
Qwen3.8-27B & 5552 / 381 & 94.77 & 94.44 & 0.935 / 0.634 & 2.344 & 0.825 & 1.520 \\
 &  & \suppci{[92.24, 96.97]} & \suppci{[92.06, 96.58]} &  & \suppci{[1.287, 3.478]} & \suppci{[0.198, 1.646]} & \suppci{[0.830, 2.352]} \\[1.6pt]
\bottomrule
\end{tabular*}
\end{table}

The native option probabilities $q$ can change even when the selected answer stays fixed. Across the six native deployments with unanimous observed repeats, baseline--variant total variation ranges from 0.0096 to 0.0495, while total variation between repeats is at most 0.000025. \Cref{tab:native-probability-summary} also gives the multiclass Brier score (summed over options)~\cite{brier1950verification}, negative log-likelihood (reference probability floored at $10^{-12}$), and expected calibration error (ECE). ECE compares accuracy with the probability assigned to the selected option in ten equal-width bins~\cite{guo2017calibration}.

\begin{table}[htbp]
\centering
\caption{\textbf{Changes in native probability vectors and calibration.} The total-variation column compares baseline and variant probability vectors and includes its 95\% interval. The paired columns give calibration scores for the baseline and variant.}
\label{tab:native-probability-summary}
\small
\renewcommand{\arraystretch}{1.12}
\setlength{\tabcolsep}{2.1pt}
\begin{tabular*}{\linewidth}{@{}l@{\extracolsep{\fill}}rlrrrrrr@{}}
\toprule
& \multicolumn{2}{c}{Baseline--variant $q$-TV} & \multicolumn{2}{c}{Brier score} & \multicolumn{2}{c}{NLL} & \multicolumn{2}{c}{ECE} \\
\cmidrule(lr){2-3}\cmidrule(lr){4-5}\cmidrule(lr){6-7}\cmidrule(l){8-9}
\vdTableHead{Deployment} & \vdTableHead{Estimate} & \vdTableHead{95\% CI} & \vdTableHead{Base} & \vdTableHead{Variant} & \vdTableHead{Base} & \vdTableHead{Variant} & \vdTableHead{Base} & \vdTableHead{Variant} \\
\midrule
JEV 1.14.0 & 0.0126 & [0.0099, 0.0158] & 0.0559 & 0.0583 & 0.1107 & 0.1147 & 0.0374 & 0.0303 \\
GPT-6 Luna (Decisions) & 0.0495 & [0.0421, 0.0572] & 0.1825 & 0.1846 & 0.3421 & 0.3809 & 0.0665 & 0.0443 \\
D1-3B & 0.0172 & [0.0147, 0.0199] & 0.1657 & 0.1690 & 0.3252 & 0.3295 & 0.0807 & 0.0693 \\
Clef-Flash & 0.0136 & [0.0113, 0.0159] & 0.1078 & 0.1069 & 0.2216 & 0.2203 & 0.0695 & 0.0660 \\
D3-Flash & 0.0104 & [0.0085, 0.0123] & 0.0889 & 0.0898 & 0.1682 & 0.1697 & 0.0445 & 0.0286 \\
JEV-Omni & 0.0302 & [0.0255, 0.0360] & 0.2580 & 0.2507 & 0.4674 & 0.4573 & 0.1123 & 0.0883 \\
JEV-27B-VL & 0.0140 & [0.0112, 0.0171] & 0.0662 & 0.0662 & 0.1226 & 0.1258 & 0.0460 & 0.0357 \\
PPLX-Decider v1.2 & 0.0096 & [0.0078, 0.0117] & 0.0490 & 0.0487 & 0.1005 & 0.1010 & 0.0424 & 0.0385 \\
\bottomrule
\end{tabular*}
\end{table}

\Needspace{0.72\textheight}
\subsection{Paired deployment comparisons}
\label{sec:supp-paired}

\Cref{tab:primary-endpoints} gives both component estimates for each of the seven native--greedy pairs in \cref{tab:model-configuration}. Planned variant accuracy uses all 5,561 variants. Joint correct-to-wrong transitions (CE) require a valid answer on each image in both deployments, and visual shift requires two. For example, GPT-6 Luna (Decisions) has $100\widehat S=6.473$ on the 5,458 pairs shared with GPT-6 Luna (Responses), compared with 6.142 on its full set of 5,561. Paired CE is lower for GPT-6 Luna (Decisions), JEV-27B-VL, and PPLX-Decider v1.2 than for their respective greedy counterparts, with all three intervals below zero.

\begin{table}[!ht]
\centering
\caption{\textbf{Prespecified deployment comparisons.} Each group names the native deployment first and its greedy counterpart second. Both estimates use the same eligible variants. Differences are native minus greedy, with unadjusted 95\% paired cluster-bootstrap intervals. Bold intervals exclude zero. Accuracy and joint CE differences are percentage points.}
\label{tab:primary-endpoints}
\small
\renewcommand{\arraystretch}{1.12}
\setlength{\tabcolsep}{2pt}
\begin{tabular*}{\linewidth}{@{}l@{\extracolsep{\fill}}rrrrl@{}}
\toprule
\vdTableHead{Endpoint} & \vdTableHead{Variants} & \vdTableHead{Native} & \vdTableHead{Greedy} & \vdTableHead{$\Delta$} & \vdTableHead{95\% CI} \\
\midrule
\vdTableGroup{6}{GPT-6 Luna (Decisions)\enspace\textnormal{vs.}\enspace GPT-6 Luna (Responses)} \\
$100S$ & 5458 & 6.473 & 7.417 & $-$0.944 & [$-$3.552, +1.470] \\
Accuracy (\%) & 5561 & 86.748 & 84.176 & +2.572 & [$-$0.665, +6.166] \\
CE (\%) & 5475 & 2.981 & 5.612 & {\bfseries\boldmath $-$2.631} & {\bfseries\boldmath [$-$4.813, $-$0.601]} \\
\vdTableGroup{6}{D1-3B\enspace\textnormal{vs.}\enspace LFM2.5-VL-3B} \\
$100S$ & 5489 & 2.051 & 2.390 & $-$0.339 & [$-$1.691, +1.117] \\
Accuracy (\%) & 5561 & 89.131 & 90.395 & $-$1.264 & [$-$4.441, +2.039] \\
CE (\%) & 5489 & 1.257 & 1.597 & $-$0.340 & [$-$1.593, +0.952] \\
\vdTableGroup{6}{Clef-Flash\enspace\textnormal{vs.}\enspace Qwen3.5-9B} \\
$100S$ & 5559 & 1.438 & 0.453 & {\bfseries\boldmath +0.985} & {\bfseries\boldmath [+0.046, +2.064]} \\
Accuracy (\%) & 5561 & 92.781 & 96.937 & {\bfseries\boldmath $-$4.156} & {\bfseries\boldmath [$-$6.632, $-$1.761]} \\
CE (\%) & 5560 & 0.203 & 0.454 & $-$0.251 & [$-$0.792, +0.151] \\
\vdTableGroup{6}{D3-Flash\enspace\textnormal{vs.}\enspace Qwen3.5-9B} \\
$100S$ & 5559 & 0.853 & 0.453 & +0.400 & [$-$0.274, +1.038] \\
Accuracy (\%) & 5561 & 93.566 & 96.937 & {\bfseries\boldmath $-$3.371} & {\bfseries\boldmath [$-$5.682, $-$1.244]} \\
CE (\%) & 5560 & 0.470 & 0.454 & +0.016 & [$-$0.617, +0.608] \\
\vdTableGroup{6}{JEV-Omni\enspace\textnormal{vs.}\enspace Gemma 4 12B IT} \\
$100S$ & 5530 & 3.898 & 1.231 & {\bfseries\boldmath +2.667} & {\bfseries\boldmath [+1.265, +4.118]} \\
Accuracy (\%) & 5561 & 79.467 & 95.057 & {\bfseries\boldmath $-$15.590} & {\bfseries\boldmath [$-$18.953, $-$12.113]} \\
CE (\%) & 5548 & 1.809 & 1.435 & +0.374 & [$-$0.728, +1.508] \\
\vdTableGroup{6}{JEV-27B-VL\enspace\textnormal{vs.}\enspace Qwen3.8-27B} \\
$100S$ & 5552 & 1.287 & 1.520 & $-$0.232 & [$-$1.198, +0.698] \\
Accuracy (\%) & 5561 & 95.213 & 94.439 & +0.775 & [$-$1.971, +3.482] \\
CE (\%) & 5560 & 0.313 & 1.162 & {\bfseries\boldmath $-$0.849} & {\bfseries\boldmath [$-$1.684, $-$0.141]} \\
\vdTableGroup{6}{PPLX-Decider v1.2\enspace\textnormal{vs.}\enspace Qwen3.8-27B} \\
$100S$ & 5552 & 0.606 & 1.520 & $-$0.914 & [$-$1.835, +0.009] \\
Accuracy (\%) & 5561 & 96.657 & 94.439 & +2.218 & [$-$0.788, +5.027] \\
CE (\%) & 5560 & 0.315 & 1.162 & {\bfseries\boldmath $-$0.846} & {\bfseries\boldmath [$-$1.713, $-$0.026]} \\
\bottomrule
\end{tabular*}
\end{table}

\clearpage
\subsection{Visual shift across domains and edits}
\label{sec:supp-profiles}

How much does each domain contribute to visual shift? \Cref{tab:domain-sensitivity} omits each domain in turn and averages over the five retained domains. All 78 estimates remain positive. The smallest is $100\widehat S=0.077$ for JEV 1.14.0 when geometry is omitted. In the source breakdown for the seven deployments with unanimous repeats (Fig.~\VDMainRef{fig:stability-heatmap}{5}), Geometry3K has the largest shift for six. For D1-3B, PlotQA and Geometry3K give similar estimates, 4.68 and 4.64.

\begin{table}[!ht]
\centering
\caption{\textbf{Visual shift after omitting one domain.} Full is the six-domain estimate of $100\widehat S$ in Tab.~\VDMainRef{tab:native-results}{3}. Each remaining column averages the five retained domains with equal weight. Charts averages ChartQA and PlotQA within the domain. Each source retains its original eligible pairs and weights. All entries are point estimates.}
\label{tab:domain-sensitivity}
\small
\renewcommand{\arraystretch}{1.12}
\setlength{\tabcolsep}{2.5pt}
\begin{tabular*}{\linewidth}{@{}l@{\extracolsep{\fill}}rrrrrrr@{}}
\toprule
& & \multicolumn{6}{c}{Domain omitted}\\
\cmidrule(l){3-8}
\vdTableHead{Deployment} & \vdTableHead{Full} & \vdTableHead{Scenes} & \vdTableHead{Scene text} & \vdTableHead{Documents} & \vdTableHead{Charts} & \vdTableHead{Diagrams} & \vdTableHead{Geometry} \\
\vdTableGroup{8}{Native decision deployments} \\
JEV 1.14.0 & 0.393 & 0.426 & 0.472 & 0.472 & 0.439 & 0.472 & 0.077 \\
GPT-6 Luna (Decisions) & 6.142 & 5.999 & 6.919 & 7.181 & 6.430 & 6.458 & 3.862 \\
D1-3B & 1.984 & 2.306 & 1.922 & 2.286 & 1.791 & 2.145 & 1.452 \\
Clef-Flash & 1.435 & 1.629 & 1.571 & 1.721 & 1.489 & 1.697 & 0.499 \\
D3-Flash & 0.851 & 0.929 & 1.022 & 0.951 & 0.919 & 0.901 & 0.387 \\
JEV-Omni & 3.919 & 4.228 & 3.967 & 4.396 & 3.827 & 4.188 & 2.909 \\
JEV-27B-VL & 1.261 & 1.402 & 1.393 & 1.442 & 1.357 & 1.316 & 0.656 \\
PPLX-Decider v1.2 & 0.672 & 0.770 & 0.807 & 0.736 & 0.704 & 0.734 & 0.283 \\
\vdTableGroup{8}{Greedy generative deployments} \\
GPT-6 Luna (Responses) & 7.417 & 8.284 & 5.925 & 7.720 & 8.017 & 7.832 & 6.723 \\
LFM2.5-VL-3B & 2.390 & 2.786 & 2.804 & 2.779 & 2.409 & 2.844 & 0.718 \\
Gemma 4 12B IT & 1.231 & 0.749 & 1.354 & 1.191 & 1.380 & 1.231 & 1.483 \\
Qwen3.5-9B & 0.453 & 0.421 & 0.364 & 0.544 & 0.481 & 0.528 & 0.383 \\
Qwen3.8-27B & 1.520 & 1.277 & 1.643 & 1.682 & 1.205 & 1.739 & 1.573 \\
\bottomrule
\end{tabular*}
\end{table}

On the 291 questions eligible for both spatial framing and photometric edits, spatial framing gives the larger shift for all 13 deployments. The differences range from 0.484 to 3.340 on the $100\widehat S$ scale.

\clearpage
\subsection{Error ranking with visual probes}
\label{sec:supp-ranking}

Two probes, either on the same image or on two edited images, predict an error on a separate baseline call (\cref{fig:overview}). \Cref{tab:probe-absolute} gives the absolute area under the risk--coverage curve (AURC) and the number of valid questions for each strategy. Table~\VDMainRef{tab:visual-probe-utility}{4} compares strategies on the questions valid for both. Among the native deployments, confidence yields the lowest AURC on all eight under both strategies (\cref{tab:probe-absolute}). For GPT-6 Luna (Decisions), Clef-Flash, and JEV-Omni, visual probes improve both disagreement and probability-based ($q$-TV) rankings relative to same-image probes.

\begin{figure}[!ht]
\centering
\includegraphics[width=\textwidth,height=0.27\textheight,keepaspectratio]{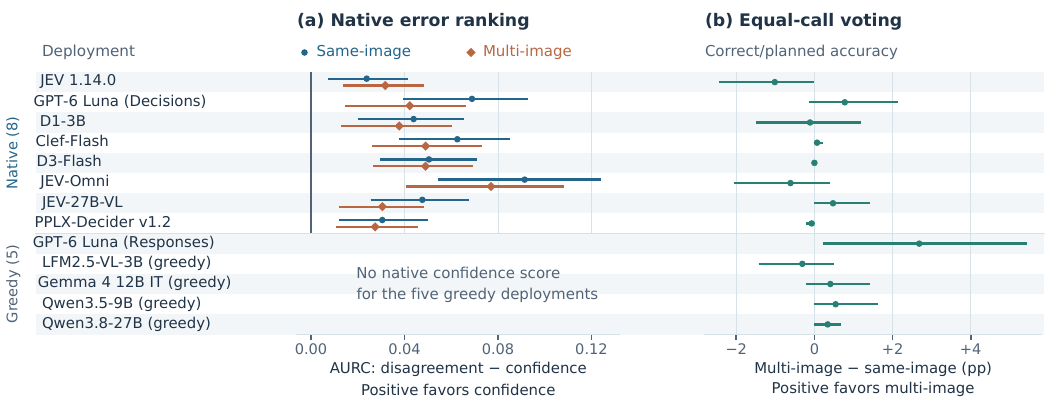}
\caption{\textbf{Error ranking and voting at equal call budgets.} \textbf{(a)} Positive values indicate lower AURC for native confidence than for answer disagreement. Values are on the original AURC scale. \textbf{(b)} Positive values indicate higher planned accuracy for multi-image voting. Bars show 95\% paired cluster-bootstrap intervals.}
\label{fig:utility-comparisons}
\end{figure}

\begin{table}[!ht]
\centering
\caption{\textbf{Held-out error ranking with the same two-call budget.} Each score cell gives same-image / multi-image AURC ($\times100$, lower is better). The question counts refer to valid same-image, multi-image, and shared ranking sets, respectively. The last column gives multi-image minus same-image confidence AURC with its paired 95\% interval. Table~\VDMainRef{tab:visual-probe-utility}{4} reports paired disagreement and $q$-TV contrasts.}
\label{tab:probe-absolute}
\fontsize{8.5}{10}\selectfont
\renewcommand{\arraystretch}{1.12}
\setlength{\tabcolsep}{3pt}
\begin{tabular*}{\linewidth}{@{\extracolsep{\fill}}lccccc@{}}
\toprule
& & \multicolumn{3}{c}{AURC $\times 100$ (same / multi)} & \\
\cmidrule(lr){3-5}
\vdTableHead{Deployment} & \vdTableHead{\shortstack{Questions\\same / multi / shared}} & \vdTableHead{Disagreement} & \vdTableHead{$q$-TV} & \vdTableHead{Confidence} & \vdTableHead{\shortstack{$100\Delta$ confidence\\AURC [95\% CI]}} \\
\vdTableGroup{6}{Native decision deployments} \\
JEV 1.14.0 & 381 / 381 / 381 & 2.97 / 3.81 & 0.81 / 1.41 & 0.59 / 0.63 & $+0.042\;[-0.129, +0.298]$ \\
GPT-6 Luna (Decisions) & 381 / 381 / 381 & 12.88 / 10.58 & 12.88 / 7.89 & 6.00 / 6.36 & $+0.363\;[-0.783, +1.679]$ \\
D1-3B & 381 / 381 / 381 & 10.05 / 9.66 & 10.05 / 10.10 & 5.66 / 5.89 & $+0.227\;[-0.541, +1.188]$ \\
Clef-Flash & 381 / 381 / 381 & 7.69 / 6.20 & 7.69 / 2.33 & 1.43 / 1.30 & $-0.127\;[-0.462, +0.101]$ \\
D3-Flash & 381 / 381 / 381 & 6.35 / 6.15 & 6.35 / 2.88 & 1.31 / 1.25 & $-0.060\;[-0.290, +0.124]$ \\
JEV-Omni & 381 / 381 / 381 & 20.16 / 18.49 & 20.16 / 11.16 & 11.01 / 10.80 & $-0.219\;[-0.917, +0.368]$ \\
JEV-27B-VL & 381 / 381 / 381 & 5.43 / 3.76 & 1.44 / 2.75 & 0.67 / 0.71 & $+0.041\;[-0.131, +0.307]$ \\
PPLX-Decider v1.2 & 381 / 381 / 381 & 3.37 / 2.99 & 3.37 / 0.67 & 0.32 / 0.25 & $-0.070\;[-0.234, +0.000]$ \\
\vdTableGroup{6}{Greedy generative deployments} \\
GPT-6 Luna (Responses) & 369 / 368 / 366 & 11.57 / 8.26 & \textemdash & \textemdash & \textemdash \\
LFM2.5-VL-3B & 378 / 377 / 377 & 7.39 / 6.37 & \textemdash & \textemdash & \textemdash \\
Gemma 4 12B IT & 381 / 378 / 378 & 2.95 / 2.63 & \textemdash & \textemdash & \textemdash \\
Qwen3.5-9B & 379 / 380 / 379 & 2.51 / 2.11 & \textemdash & \textemdash & \textemdash \\
Qwen3.8-27B & 379 / 380 / 379 & 4.94 / 3.68 & \textemdash & \textemdash & \textemdash \\
\bottomrule
\end{tabular*}
\end{table}

\clearpage
\subsection{Voting at equal call budgets}
\label{sec:supp-voting}

\Cref{tab:ten-votes} compares the two three-call votes on all 381 eligible questions. For GPT-6 Luna (Responses), multi-image voting increases planned accuracy by 2.683 percentage points [0.223, 5.449]. It also raises valid-output coverage from 98.1\% to 99.5\%. \Cref{fig:utility-comparisons}(b) shows the paired estimates and intervals for all 13 deployments.

\begin{table}[!ht]
\centering
\caption{\textbf{Voting accuracy and valid outputs on 381 questions.} Both strategies use three calls. Accuracy uses all eligible questions. The paired difference is multi-image minus same-image in percentage points. Brackets give 95\% bootstrap intervals. Coverage uses the same six-domain weights.}
\label{tab:ten-votes}
\fontsize{8.5}{10}\selectfont
\renewcommand{\arraystretch}{1.12}
\setlength{\tabcolsep}{2pt}
\begin{tabular*}{\linewidth}{@{\extracolsep{\fill}}lcccc@{}}
\toprule
\vdTableHead{Deployment} & \vdTableHead{\shortstack{Same-image vote\\Accuracy (\%)}} & \vdTableHead{\shortstack{Multi-image vote\\Accuracy (\%)}} & \vdTableHead{\shortstack{Paired difference\\(pp) [95\% CI]}} & \vdTableHead{\shortstack{Valid output (\%)\\same / multi}} \\
\vdTableGroup{5}{Native decision deployments} \\
JEV 1.14.0 & 95.926 [93.386, 98.209] & 94.913 [92.152, 97.477] & $-$1.013 [$-$2.442, +0.000] & 100.00 / 100.00 \\
GPT-6 Luna (Decisions) & 87.117 [83.560, 90.720] & 87.895 [84.081, 91.418] & +0.778 [$-$0.136, +2.139] & 100.00 / 100.00 \\
D1-3B & 89.949 [86.752, 92.972] & 89.838 [86.503, 92.929] & $-$0.111 [$-$1.487, +1.184] & 100.00 / 100.00 \\
Clef-Flash & 92.312 [89.051, 95.401] & 92.380 [89.119, 95.482] & +0.068 [+0.000, +0.210] & 100.00 / 100.00 \\
D3-Flash & 93.646 [90.529, 96.359] & 93.646 [90.529, 96.359] & +0.000 [+0.000, +0.000] & 100.00 / 100.00 \\
JEV-Omni & 79.844 [75.918, 83.952] & 79.233 [75.123, 83.189] & $-$0.612 [$-$2.068, +0.401] & 100.00 / 100.00 \\
JEV-27B-VL & 94.567 [91.797, 97.165] & 95.043 [92.408, 97.508] & +0.476 [+0.000, +1.429] & 100.00 / 100.00 \\
PPLX-Decider v1.2 & 96.630 [94.211, 98.685] & 96.561 [94.146, 98.672] & $-$0.068 [$-$0.208, +0.000] & 100.00 / 100.00 \\
\vdTableGroup{5}{Greedy generative deployments} \\
GPT-6 Luna (Responses) & 85.865 [81.507, 89.994] & 88.548 [84.705, 92.110] & +2.683 [+0.223, +5.449] & 98.10 / 99.52 \\
LFM2.5-VL-3B & 91.345 [88.211, 94.369] & 91.035 [87.587, 94.165] & $-$0.310 [$-$1.429, +0.500] & 98.62 / 98.62 \\
Gemma 4 12B IT & 95.707 [93.183, 97.825] & 96.115 [93.717, 98.100] & +0.408 [$-$0.203, +1.429] & 100.00 / 100.00 \\
Qwen3.5-9B & 96.775 [94.427, 98.777] & 97.319 [95.103, 99.093] & +0.544 [+0.000, +1.632] & 100.00 / 100.00 \\
Qwen3.8-27B & 95.129 [92.502, 97.296] & 95.471 [92.847, 97.637] & +0.342 [+0.000, +0.689] & 100.00 / 100.00 \\
\bottomrule
\end{tabular*}
\end{table}

On the 377 questions answered by both votes, the six-domain weighted gain and loss rates for GPT-6 Luna (Responses) are 2.486\% and 1.108\%, giving a net gain of 1.377 percentage points (\cref{tab:vote-common-valid}). For an independent interval check, we resampled all 381 eligible questions within source. In each draw, we divided gains minus losses by common valid questions in each source, then applied the six-domain weights. The four unmatched Geometry3K questions enter the resampling and are excluded from that source's common-valid denominator. The resulting 95\% percentile interval from 2,000 draws is $[-0.915,+3.860]$ percentage points.

\begin{table}[!ht]
\centering
\caption{\textbf{Common valid outputs in equal-call voting for GPT-6 Luna (Responses).}
Counts compare the same-image vote with the multi-image vote on the same question. A gain or loss changes correctness. Concordant votes have equal correctness and may select different wrong options. The six-domain macro gives each chart source half of the chart-domain weight.}
\label{tab:vote-common-valid}
\small
\renewcommand{\arraystretch}{1.12}
\setlength{\tabcolsep}{5pt}
\begin{tabular*}{\linewidth}{@{\extracolsep{\fill}}lrrrrrr@{}}
\toprule
& & & \multicolumn{3}{c}{Valid under both votes} & \\
\cmidrule(lr){4-6}
\vdTableHead{Source} & \vdTableHead{Planned} & \vdTableHead{Common valid} & \vdTableHead{Gains} & \vdTableHead{Losses} & \vdTableHead{Concordant} & \vdTableHead{Unmatched} \\
\midrule
GQA        & 45  & 45  & 1 & 0 & 44  & 0 \\
TextVQA    & 37  & 37  & 1 & 1 & 35  & 0 \\
DocVQA     & 47  & 47  & 1 & 1 & 45  & 0 \\
ChartQA    & 50  & 50  & 1 & 1 & 48  & 0 \\
PlotQA     & 122 & 122 & 1 & 2 & 119 & 0 \\
AI2D       & 45  & 45  & 0 & 0 & 45  & 0 \\
Geometry3K & 35  & 31  & 2 & 0 & 29  & 4 \\
\midrule
All questions & 381 & 377 & 7 & 5 & 365 & 4 \\
\bottomrule
\end{tabular*}
\end{table}

\clearpage
\section{Illustrated Visual Decisions}
\label{sec:supp-case-studies}

\subsection{Coin dates and spatial relations}
The eight questions in this section span all seven datasets and the four transformation families in Table~\VDMainRef{tab:operation-taxonomy}{2}. Each example pairs a short version of the question with both complete inputs, a close-up of the evidence, and the three answers returned on each image. In \cref{fig:supp-photo-evidence}, one question uses the text identifying an exhibit, and the other uses the relative positions of two objects.

\begin{center}
\begin{minipage}{\textwidth}
\captionsetup{type=figure}
\centering
\includegraphics[width=\linewidth]{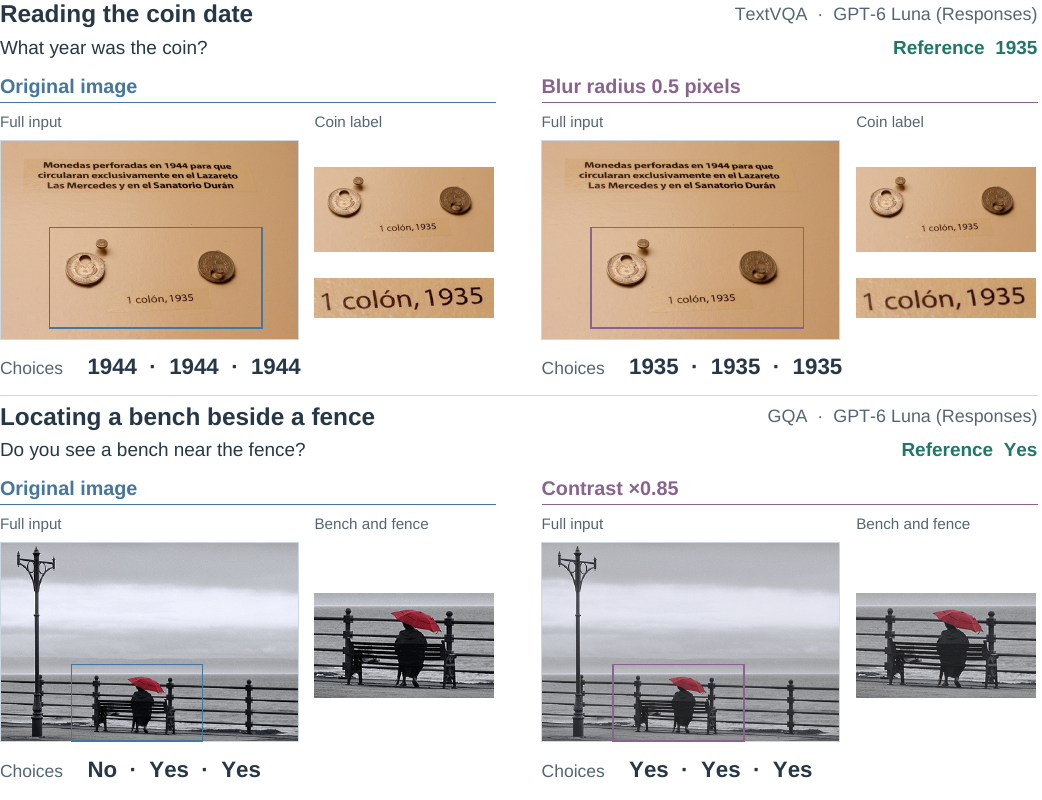}
\caption{\textbf{Reading photographs after blur and contrast edits.} The boxes locate the enlarged details. Within each pair the complete images share one display scale, and corresponding details have the same magnification. Choices appear in call order.}
\label{fig:supp-photo-evidence}
\end{minipage}
\end{center}

\paragraph{Two dates on one display.}
The exhibit heading mentions 1944, while the label directly beneath the coins gives the denomination and the year 1935. The question asks for the coin's year. The label remains legible after the mild blur, and all three calls on that image return 1935.

\paragraph{Repeat variability in the bench example.}
The contrast edit preserves the bench, the fence rails, and their positions. The answer Yes appears in two of three original calls and all three edited-image calls. Three of the nine cross-image call pairs disagree, so $\widehat C=1/3$. On the original image, four of the six ordered repeat pairs disagree ($\widehat W_0=2/3$). The edited-image repeats agree ($\widehat W_t=0$). The repeat term $\widehat B=1/3$ accounts for the observed cross-image disagreement, giving $\widehat S=0$.

\clearpage
\subsection{Bar values and legend entries}
The two chart questions in \cref{fig:supp-chart-evidence} require different uses of a legend. One uses a series label to identify a numerical value. The other asks whether the count of bars matches the count of legend entries. Each edit preserves the relationship needed to answer its question.

\begin{center}
\begin{minipage}{\textwidth}
\captionsetup{type=figure}
\centering
\includegraphics[width=\linewidth]{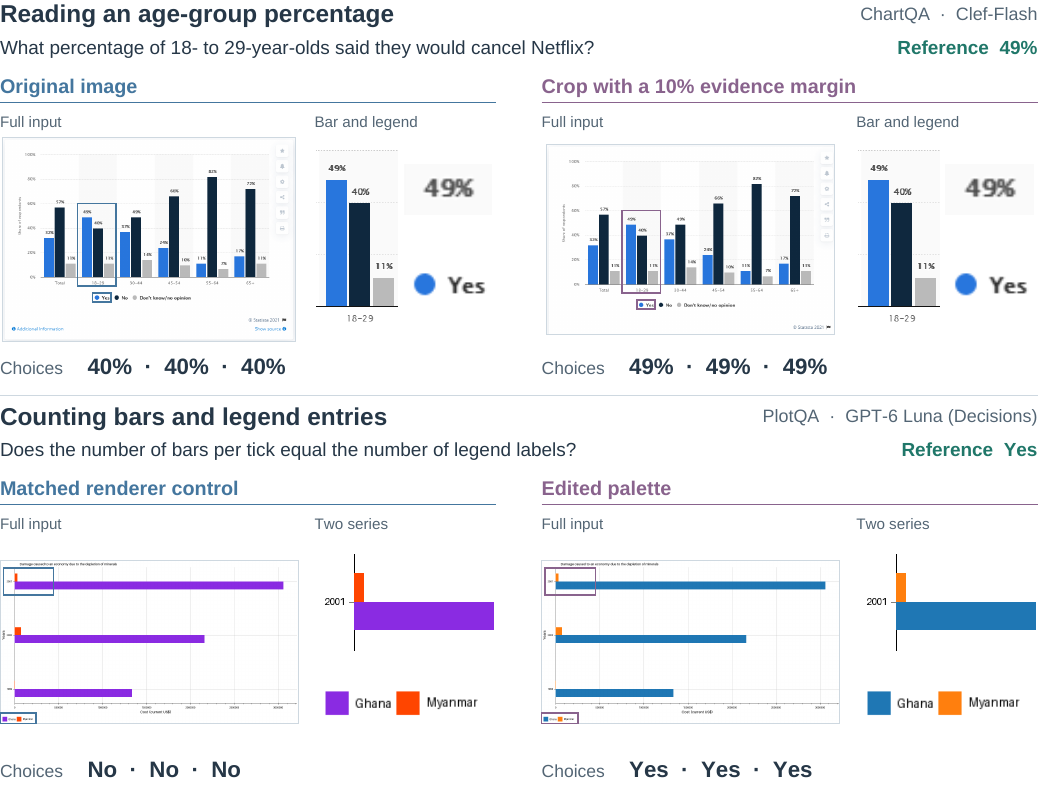}
\caption{\textbf{Reading chart evidence after a crop or palette change.} The enlarged regions show the queried age group and its legend entry in the first pair, and one tick and the two-entry legend in the second. The palette comparison uses a control drawn by the same renderer as the variant.}
\label{fig:supp-chart-evidence}
\end{minipage}
\end{center}

\paragraph{Matching a value to its series.}
The 18--29 age group contains three bars. The Yes swatch identifies the blue bar, which carries the 49\% label. Cropping the chart retains the age label, bar values, and color mapping together. Clef-Flash selects 49\% on each of the three calls to the cropped image.

\paragraph{Counting series after a palette change.}
In the PlotQA control, each year has one bar for Ghana and one for Myanmar. The edited palette changes each bar color together with its legend swatch. The two bars still correspond to two legend entries. GPT-6 Luna (Decisions) selects Yes on all three edited-image calls. In both chart examples the calls agree within each image and differ across images, yielding $\widehat B=0$ and $\widehat C=\widehat S=1$ for each illustrated pair.

\clearpage
\subsection{Triangle sides and food-web links}
In \cref{fig:supp-diagram-evidence}, the answer depends on a relation between marks. The geometry question requires identifying which side is the hypotenuse. In the food web, the direction of an arrow identifies a prey animal for the grebes.

\begin{center}
\begin{minipage}{\textwidth}
\captionsetup{type=figure}
\centering
\includegraphics[width=\linewidth]{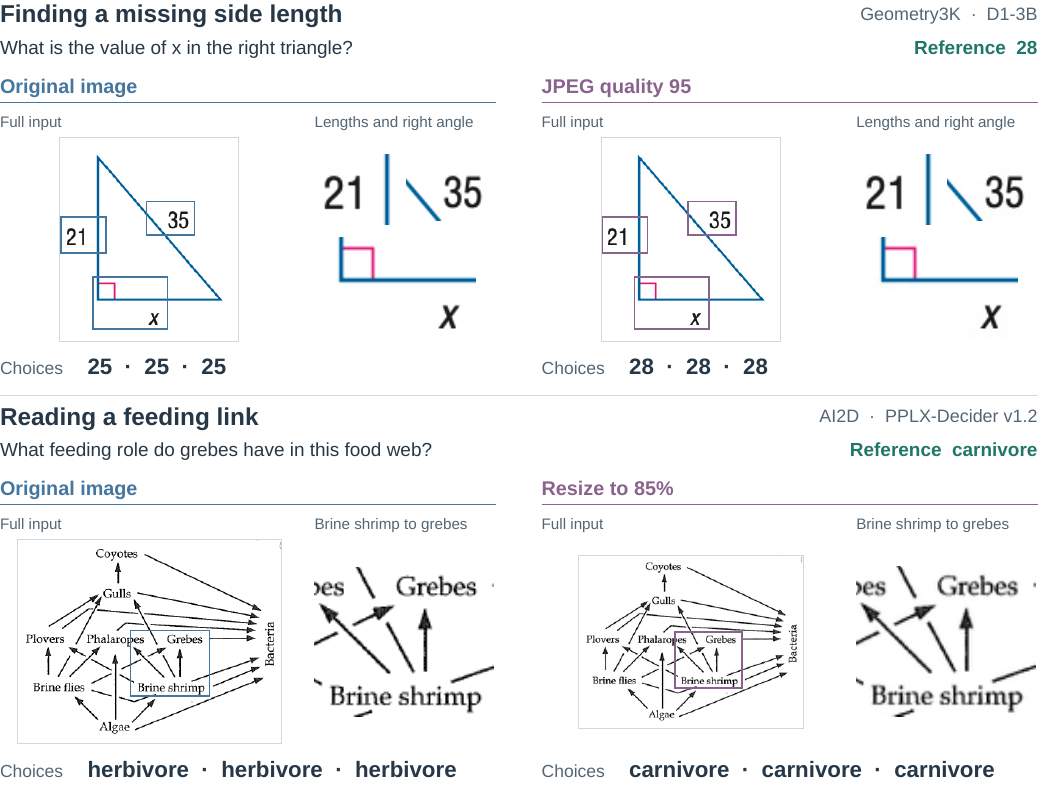}
\caption{\textbf{Geometry and food-web reasoning after compression or resizing.} The enlarged regions identify the triangle's side labels and the feeding relation in the food web. For the resized diagram, the close-ups cover the same region of the drawing in both presentations.}
\label{fig:supp-diagram-evidence}
\end{minipage}
\end{center}

\paragraph{Recovering the missing leg.}
The right-angle marker places the sides labeled $21$ and $x$ on the legs of the triangle. The side opposite that marker is labeled $35$. Thus $x=\sqrt{35^2-21^2}=28$. Both labels and the marker remain visible after JPEG compression. D1-3B returns 25 on all three original calls and 28 on all three calls to the compressed image.

\paragraph{Tracing a feeding link.}
A vertical arrow runs from brine shrimp to grebes. This link identifies an animal that the grebes eat and supports the reference answer, \emph{carnivore}. Resizing the entire diagram preserves the arrowhead and both labels. PPLX-Decider v1.2 selects \emph{herbivore} on the original and \emph{carnivore} on the resized diagram, with unanimous answers on each.

\clearpage
\subsection{Document stamps and bottle labels}
\Cref{fig:supp-reading-evidence} shows two acquisition edits with different effects on the observed choices. One question asks for the type of a scanned document. The other first requires locating a bottle by its color, then identifying its brand.

\begin{center}
\begin{minipage}{\textwidth}
\captionsetup{type=figure}
\centering
\includegraphics[width=\linewidth]{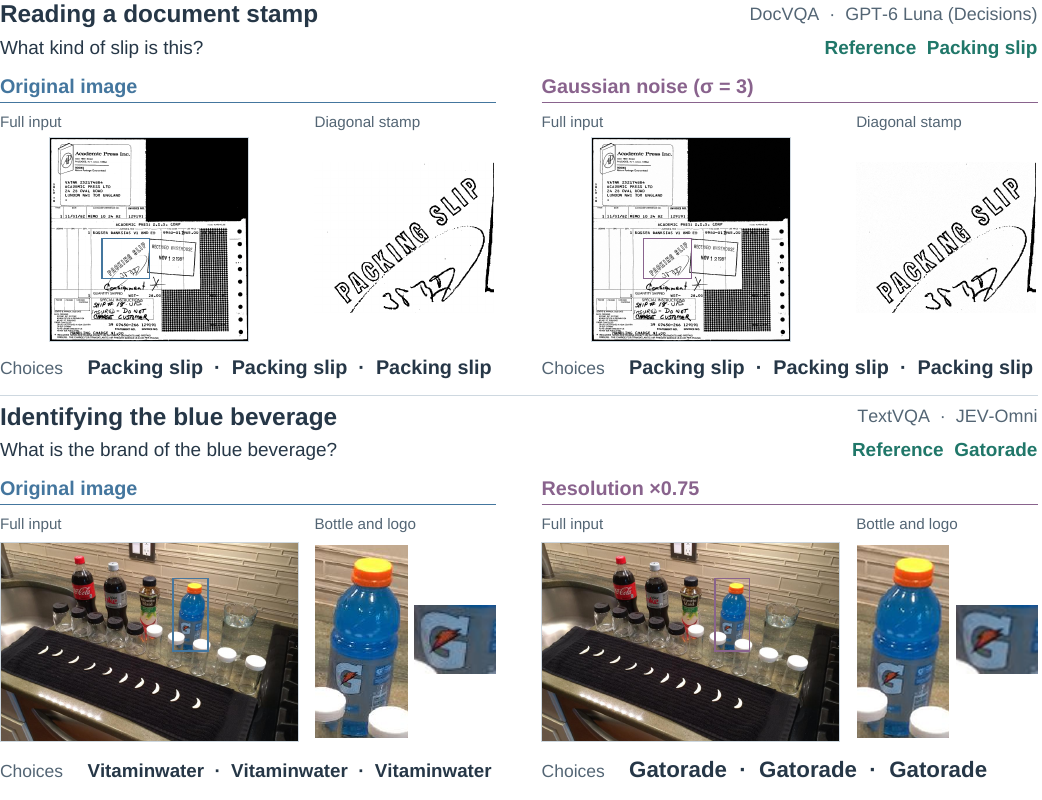}
\caption{\textbf{Recognizing printed evidence after noise or a change in resolution.} The close-ups locate the diagonal heading on the scanned form and the emblem on the blue bottle. All three choices are shown for each input.}
\label{fig:supp-reading-evidence}
\end{minipage}
\end{center}

\paragraph{Identifying the form.}
The scan includes an invoice-number field, but the diagonal heading reads \emph{Packing Slip}. The heading identifies the type of document and remains legible after noise is added. GPT-6 Luna (Decisions) returns \emph{Packing slip} on all six calls, yielding $\widehat C=\widehat B=\widehat S=0$ for this pair.

\paragraph{Identifying the drink brand.}
The orange-capped blue bottle carries a large G with a lightning bolt. That emblem is visible in both presentations and distinguishes Gatorade from the other brands offered. JEV-Omni returns \emph{Vitaminwater} on the original photograph and \emph{Gatorade} on the reduced-resolution version. The three calls agree within each presentation, so the between-image change is captured entirely by $\widehat S$.

\section{Additional Related Work}
\label{sec:supp-related}

\noindent\textbf{Sensitivity to presentation.}
Language models can change their outputs or accuracy when the input presentation changes without changing the correct answer, including under task-irrelevant context~\cite{wang2025adaptive}, the same question or tool request in another language~\cite{xu2025crosslingual,luo2026lost}, and the same graph problem in another input representation~\cite{xu2026gta}. In multimodal settings, models show performance shifts across artistic, sensor, and application image styles~\cite{cai2024benchlmm}, and joint image and text perturbations can manipulate their rankings of items~\cite{du2026mgeo}. Vision-language models given an image and a caption that conflict often favor one modality~\cite{hua2025conflicting}.

\noindent\textbf{Evaluation and judges.}
Studies of LLM judges trace scoring bias to internal model representations~\cite{xu2026unfairjudge} and show contamination through preference leakage between synthetic data generators and evaluators~\cite{li2026preference}. In multi-agent systems, auditing frameworks evaluate communication through conditional answer revision, showing that similar aggregate accuracy can hide different revision behaviors~\cite{li2026beyond}.

\noindent\textbf{Error signals.}
Related work analyzes and mitigates hallucination in vision-language models through counterfactual causal analysis~\cite{li2025treble} and examines how fine-tuning objectives shape layer-wise representations for hallucination detection in language models~\cite{wan2026layerwise}. In decision models, the same calibrated choice distribution can reflect disagreement among confident respondents or uncertainty within a shared belief~\cite{li2026calibrated}.

\noindent\textbf{Agents.}
Visual agents control computer interfaces from purely visual inputs~\cite{wang2025ponder}. Reliability studies examine tool-use robustness under deployment perturbations~\cite{zhou2026agentrobustbench}. CatchBench audits an agent from its declared configuration before a run, a partial trace during it, and the finished trace after it~\cite{zhao2026catchbench}.

\end{document}